\documentclass[11pt,letterpaper]{article}

\usepackage[T1]{fontenc}
\usepackage[letterpaper,margin=1in]{geometry}

\usepackage{amsmath,amssymb,amsthm}
\usepackage{microtype}
\usepackage{graphicx}
\usepackage{float}
\usepackage{xcolor}
\usepackage[normalem]{ulem}
\usepackage{tikz}
\usetikzlibrary{arrows.meta}
\usepackage[section]{placeins}
\usepackage{needspace}
\usepackage[colorlinks=true,linkcolor=black,citecolor=black,urlcolor=black]{hyperref}
\hypersetup{hidelinks}
\usepackage{cleveref}

\theoremstyle{plain}
\newtheorem{theorem}{Theorem}
\newtheorem{corollary}{Corollary}
\newtheorem{proposition}{Proposition}
\newtheorem{lemma}{Lemma}
\theoremstyle{definition}
\newtheorem{definition}{Definition}
\newtheorem{property}{Property}
\theoremstyle{remark}

\theoremstyle{plain}

\allowdisplaybreaks

\newcommand{\VC}{\operatorname{VC}}
\newcommand{\LD}{\operatorname{LD}}
\newcommand{\supp}{\operatorname{supp}}
\newcommand{\cH}{\mathcal H}
\newcommand{\cD}{\mathcal D}
\newcommand{\E}{\mathbb E}
\newcommand{\Prob}{\mathbb P}

\title{Separating Online and Private Learnability Using Random Graphs}
\author{%
Shay Moran\textsuperscript{1,2,3,4}\quad
Alexander Shlimovich\textsuperscript{1}\quad
Chao Yan\textsuperscript{1}\\[1ex]
\normalsize\textsuperscript{1}Department of Mathematics,
Technion -- Israel Institute of Technology\\
\normalsize\textsuperscript{2}Department of Computer Science,
Technion -- Israel Institute of Technology\\
\normalsize\textsuperscript{3}Department of Data and Decision Sciences,
Technion -- Israel Institute of Technology\\
\normalsize\textsuperscript{4}Google Research}
\date{}

\hypersetup{%
  pdftitle={Separating Online and Private Learnability Using Random Graphs},
  pdfauthor={Shay Moran, Alexander Shlimovich, Chao Yan}}

\begin{document}
\hypersetup{pageanchor=false}
\pagenumbering{roman}
\maketitle
\begin{abstract}
\normalsize
We resolve three open problems in differentially private PAC learning.
First, we construct a total multiclass concept class with an unbounded label space and Littlestone dimension two that is not approximately privately PAC learnable.
In contrast, every total multiclass class of Littlestone dimension at most one is approximately privately PAC learnable, even with no bound on the label space.
Second, we construct a partial binary concept class of Littlestone dimension one that is not approximately privately PAC learnable, whereas every such class of dimension zero is.
Thus the equivalence between online and private learnability for total binary classes does not extend to either setting~\cite{BLM2020,JKT2020,AHHM,FHMST2024}.
Finally, we answer a question of Hanneke et al.~\cite{HMST2025} by showing that finite \(k\)-Littlestone and \(k\)-monotone dimensions do not together suffice for private \(k\)-list learning.

All three separations follow from a direct construction based on cliques in random graphs. We developed this construction to give a simpler proof of a theorem of Alon, Hanneke, Holzman, and Moran~\cite{AHHM}: a partial binary class of VC dimension one can have no total disambiguation of finite VC dimension. Our construction achieves this with Littlestone dimension one as well.
\end{abstract}

\thispagestyle{empty}
\clearpage
\pagenumbering{arabic}
\hypersetup{pageanchor=true}

\section{Introduction}

This project began with an attempt to find a simpler proof of a theorem of Alon, Hanneke, Holzman, and Moran~\cite{AHHM}: a partial concept class can be PAC learnable even though none of its total completions is. Through sustained collaboration with AI, we found a direct proof based on random graphs. The construction was simple enough to ask what else it could tell us. Over the next few months, again working with AI, we used the same construction to answer an open question in private learning: finite Littlestone dimension does not suffice for differentially private PAC learning beyond the classical setting.
A different disambiguation of the same partial concept class also answers an open question about private list learning, where a prediction is correct if the true label appears anywhere in the predicted list.
Our experience illustrates how sustained collaboration with AI can help simplify an existing proof, and how that simplification can lead to new results.

\subsection{Disambiguating partial concept classes}
\label{sec:main-results}

We often make assumptions on the data that make learning easier. A prominent example is the margin assumption for linear classifiers. If the inputs have bounded norm and stay a fixed distance from the target hyperplane, the number of examples needed to learn can be bounded independently of the ambient dimension. Partial concept classes provide a unified way to study such assumptions within the PAC framework~\cite{AHHM}. A partial binary concept is a function $h\colon X\to\{-1,+1,\star\}$, where $h(x)=\star$ means that the concept is undefined at $x$. When $h$ is the target, training and test points are drawn only from the set where $h$ is defined.

Can we fill in the missing labels without sacrificing learnability? A \emph{disambiguation} of a partial class is a total class containing an extension of each of its concepts. For binary classes, both partial and total, PAC learnability is equivalent to finite VC dimension: the largest number of points on which the class realizes every binary labeling~\cite{VC1971,BEHW1989,AHHM}. The corresponding combinatorial question is therefore whether every partial class of VC dimension $d$ has a disambiguation whose VC dimension is bounded in terms of $d$ alone.

\begingroup
\theoremstyle{plain}
\newtheorem*{draftdisambiguation}{Theorem}
\begin{draftdisambiguation}[Alon--Hanneke--Holzman--Moran~{\cite[Theorem 11]{AHHM}}]
There exists a partial binary concept class of VC dimension one such that every total binary disambiguation has infinite VC dimension.
\end{draftdisambiguation}
\endgroup
\noindent The construction behind this theorem also yields separations for empirical risk minimization and sample compression in the partial setting~\cite{AHHM}. Pabbaraju~\cite{PabbarajuALT2024} used it to show that a PAC-learnable multiclass class need not admit a bounded-size sample compression scheme. Attias, Hanneke, and Ramaswami~\cite{AttiasHannekeRamaswamiALT2025} used it to show that a class can be adversarially robustly learnable without admitting a bounded-size robust sample compression scheme.

Alon et al. construct their example through a chain of reductions, from query complexity to communication complexity, then to a graph with a large gap between its biclique partition number and its chromatic number, and finally to a partial concept class~\cite{Goos2015,BousquetLagoutteThomasse2014,BalodisEtAl2023,AHHM}. Cheung, H.~Hatami, P.~Hatami, and Hosseini~\cite{CHHH2023} partly simplified this chain and showed that the separation can already occur at Littlestone dimension at most two. Alon et al.~\cite[Section~2.4.3]{AHHM} asked for a natural example that does not rely on these reductions.

\paragraph{A more direct construction.} We give a more direct proof of the theorem by constructing a partial concept class from a graph $G=(V,E)$. Each concept is specified by two disjoint cliques $A,B\subseteq V$ with no edge between them. It labels their vertices as follows:
\[
 h_{A,B}(x)=
 \begin{cases}
  +1, & x\in A,\\
  -1, & x\in B,\\
  \star, & x\notin A\cup B.
 \end{cases}
\]
Let $\mathcal H_G$ be the class of all such concepts. For every graph $G$, both its Littlestone and VC dimensions are at most one. Since VC dimension is at most Littlestone dimension, it suffices to give an online learner that makes at most one mistake. Predict arbitrarily on the first vertex. After observing that vertex $v$ and its label $y$, predict $y$ at $v$ and its neighbors, and $-y$ elsewhere. Indeed, vertices with label $y$ form a clique, and no edge joins vertices with opposite labels. Thus every prediction after the first is correct on the domain of the target concept.

To force every disambiguation to have large VC dimension, we use graphs with a pseudorandom property, which we call uniform patterns (see Property~\ref{prop:uniform} below). Roughly speaking, for every small vertex set $U$, the
intersection of $U$ with the neighborhood of a uniformly chosen vertex
outside $U$ is nearly uniform over all subsets of $U$. Any sufficiently
large graph with the required uniform patterns suffices, and a random
graph $G(N,1/2)$ has them with high probability.

\begin{theorem}[VC dimension of disambiguations]
\label{thm:disambiguation}
For almost all graphs \(G\) on \(N\) vertices, every total disambiguation
of \(\cH_G\) has VC dimension \(\Omega(\log N)\).
\end{theorem}

Taking a disjoint union of graph classes from
Theorem~\ref{thm:disambiguation} on increasingly large domains recovers
the separation of Alon et al.~\cite{AHHM} with a partial class of
Littlestone dimension one (Corollary~\ref{cor:infinite-vc-disambiguation}). The logarithmic lower bound answers a question by Cheung, H.~Hatami, P.~Hatami, and Hosseini~\cite[Problem~26, ICALP version]{CHHH2023}.

\subsection{Private PAC learning}

Differentially private PAC learning asks whether an algorithm can learn accurately while protecting the individuals whose data it learns from. The idea is that changing any one training example should have little effect on what an observer can infer from the learner's output~\cite{DMNS2006,KLNRS2008}. We give the formal definitions in the preliminaries.

For total binary classes, approximate private PAC learnability is equivalent to finite Littlestone dimension~\cite{ALMM2019,BLM2020}. Because finite Littlestone dimension also characterizes online learnability~\cite{Littlestone1988,DSBSS2015}, online and private PAC learnability coincide. This equivalence extends to multiclass classification with a bounded number of labels~\cite{JKT2020,BGS2021}. A key ingredient is that for total classes over a finite label space, the threshold dimension is finite exactly when the Littlestone dimension is finite.\footnote{We define the threshold dimension \(\operatorname{TD}(\cH)\) as the largest \(d\) for which there are distinct points \(x_1,\ldots,x_d\) and two distinct labels \(a,b\) such that \(\cH\) realizes all \(d+1\) patterns \(a^i b^{d-i}\), \(0\le i\le d\), on these points in this order. In particular, we require both constant patterns. The dimension is infinite if such \(d\) are unbounded.}

What happens when the label space is unbounded, or when the concepts may be partial? In these settings, it is known that finite threshold dimension need not imply finite Littlestone dimension~\cite{AHHM,FHMST2024}. Fioravanti et al.~\cite{FHMST2024} proved that private learnability still implies finite Littlestone dimension in both settings, leaving the converse open. Our construction gives a negative answer in both cases, with the smallest possible Littlestone dimensions.

\Needspace{8\baselineskip}
\begin{theorem}[Private multiclass learning]
\label{thm:multiclass-privacy}
\leavevmode
\begin{itemize}
\setlength{\itemsep}{0pt}
\item Every total multiclass concept class of Littlestone dimension at
most one is approximately privately PAC learnable, even with an
infinite label space.
\item There exists a total multiclass concept class of Littlestone
dimension two on a countably infinite label space that is not
approximately privately PAC learnable.
\end{itemize}
\end{theorem}

\begin{theorem}[Private learning of partial binary classes]
\label{thm:privacy-partial}
There exists a partial binary concept class of Littlestone dimension one that is not approximately privately PAC learnable.
\end{theorem}

Theorem~\ref{thm:privacy-partial} is sharp because private learning is trivial for partial binary classes of Littlestone dimension zero (Appendix~\ref{app:infinite-vc-disambiguation}).

The positive multiclass result uses the standard optimal prediction rule at dimension one: any example on which the default prediction is wrong identifies the target uniquely. A private test can then return that target when enough examples identify it (Appendix~\ref{app:multiclass-ld-one}). The negative multiclass result follows from the partial one. For each partial concept, replace all its undefined values by a fresh label unique to that concept. This increases the Littlestone dimension by at most one and preserves the obstruction to private learning. The partial class used here is the very same class that gives the disambiguation separation.
Section~\ref{sec:technical-overview} describes the construction and the ideas behind the proofs.

Hanneke, Moran, Schefler, and Tsubari~\cite{HMST2025} showed that
private PAC \(k\)-list learnability requires both the \(k\)-Littlestone
dimension \(\LD_k\) and the \(k\)-monotone dimension
\(\operatorname{MD}_k\) to be finite (see Section~\ref{sec:list-learning}).
They asked whether these two conditions together suffice.
By filling in the undefined labels of the partial class from
Theorem~\ref{thm:privacy-partial} in a different way, we obtain a
negative answer even when both dimensions are one.

\begin{theorem}[Private list learning]
\label{thm:private-list-learning}
For every \(k\ge2\), there exists a total concept class \(\mathcal C_k\)
on a countable domain with \(k+1\) labels such that
\[
  \LD_k(\mathcal C_k)=\operatorname{MD}_k(\mathcal C_k)=1,
\]
yet \(\mathcal C_k\) is not approximately privately PAC \(k\)-list learnable.
\end{theorem}

\section{Construction and proof overview}
\label{sec:technical-overview}
This section describes the graph-based concept classes used in
Theorems~\ref{thm:disambiguation}--\ref{thm:private-list-learning}
and outlines the main proof ideas. Section~\ref{sec:construction}
defines the classes and states the uniform-patterns property, the key
property underlying the impossibility results. Section~\ref{sec:overview-common-obstruction}
explains how this property is used.

\subsection{The graph construction}
\label{sec:construction}

\paragraph{The partial binary class.}
Let \(G=(V,E)\) be an undirected graph on \(N\) vertices. Recall that two
cliques \(A,B\subseteq V\) are \emph{separated} if they are disjoint and there is no edge
between a vertex in \(A\) and a vertex in \(B\).
For each ordered pair of separated cliques, let
\(h_{A,B}\colon V\to\{-1,+1,\star\}\) assign \(+1\) on \(A\), \(-1\) on
\(B\), and \(\star\) elsewhere. The partial binary class is
\[
 \cH_G = \{h_{A,B} : A,B\text{ are separated cliques in }G\}.
\]
Its VC and Littlestone dimensions are both at most one
(Lemma~\ref{lem:dimensions}).

\paragraph{The total multiclass class.}
For the same graph \(G\), we obtain a total multiclass class by applying
free disambiguation~\cite{PabbarajuALT2024,HannekeMoranWaknineCOLT2024}
to \(\cH_G\). For each \(h\in\cH_G\), choose a distinct label
\(u_h\notin\{-1,+1\}\), and let \(\widetilde h\) agree with \(h\)
wherever \(h\) is defined and take the value \(u_h\) elsewhere. The total
multiclass class for \(G\) is
\[
 \widetilde{\cH}_G = \{\widetilde h : h\in\cH_G\}.
\]

\paragraph{The key property.}
Our impossibility results rely on the following property of the graphs: for every
small vertex set, the neighborhood of a uniformly chosen vertex outside
that set induces an almost uniform adjacency pattern on it:
\begin{property}[Uniform patterns]
\label{prop:uniform}
For an integer \(1\le k<|V|\) and \(0<\nu<1\), \(G\) has
\emph{\((k,\nu)\)-uniform patterns} if, for every
\(U\subseteq V\) with \(|U|\le k\) and every \(A\subseteq U\),
\begin{equation}
 (1-\nu)2^{-|U|}
 \;\le\; \Prob\bigl[\,\mathcal{N}_G(X)\cap U = A\,\bigr]
 \;\le\; (1+\nu)2^{-|U|},
 \label{eq:patterns}
\end{equation}
where \(X\) is a uniformly chosen vertex of \(V\setminus U\) and
\(\mathcal{N}_G(X)\) denotes its neighborhood in \(G\).
\end{property}
Note that there are arbitrarily
large graphs with \((k,\nu)\)-uniform patterns for every \(k\ge1\) and every \(0<\nu<1\). In fact, for fixed \(k\)
and \(\nu\), a random graph \(G(N,1/2)\) has this property with probability
tending to one as \(N\to\infty\) (Lemma~\ref{lem:quantitative-patterns}).

\subsection{Proof overview}
\label{sec:overview-common-obstruction}
To explain how the uniform-patterns property (Property~\ref{prop:uniform})
underlies our impossibility results, we focus on two new arguments: first,
why the partial binary class is not privately PAC learnable, and second,
why every disambiguation of that class has large VC dimension. The
multiclass impossibility result follows from the first argument by the
standard free-disambiguation reduction, so we leave that step to the full
proof. A different disambiguation of the same partial binary
class yields the list learning separation in Theorem~\ref{thm:private-list-learning}.
The idea is to randomly replace binary labels
by labels from a shared set of \(k-1\) new labels. At an unseen vertex,
an accurate list learner must typically reserve \(k-1\) positions for
these possible replacements, leaving just one position for the original sign.
We give the full proof in
Section~\ref{sec:private-list-learning}.
We also leave out the proof of private learnability for total
multiclass classes of Littlestone dimension at most one, which uses the
standard global-stability approach of Bun, Livni, and Moran~\cite{BLM2020}.

\subsubsection{Private learning}
Our goal is to rule out differentially private PAC learning of the partial
binary class. The key is that on a sufficiently large graph \(G\) satisfying
Property~\ref{prop:uniform}, a learner that achieves small error from a fixed
number of examples cannot be private.

To see this, consider any learner that guarantees small error at sample
size \(n\). Choose \(G\) with \((k,\nu)\)-uniform patterns, where \(k\) is a
sufficiently large constant multiple of \(n\) and \(\nu\) is a
sufficiently small constant multiple of \(1/n\). We show that if the learner achieves small error on every
distribution realizable by \(\cH_G\) at this sample size, it must violate
differential privacy.

The proof follows the logic of the classical no-free-lunch argument.
Rather than choose a hard distribution separately for each learner, we draw
a realizable distribution \(P\) at random by the procedure described below.
The learner must be accurate for every possible choice of \(P\), so it must
also be accurate on average over this draw.

To establish that differential privacy is violated, we use a weak form of reconstruction attacks: given only the hypothesis output
by the learner, the attack returns a \emph{short list} that contains a
training vertex with substantial probability. Below, we describe the
attack and show why its success contradicts differential privacy.

\paragraph{A random hard distribution.}
Assume that \(G\) has \((k,\nu)\)-uniform patterns where \(k\) is a sufficiently large constant multiple of the training
sample size \(n\) and \(\nu\) is a
sufficiently small constant multiple of \(1/n\). To draw
a realizable hard distribution, we choose an ordered pair \((A,B)\)
uniformly at random from all pairs of separated cliques of size \(k/2\)
each. For the resulting target \(h^\star=h_{A,B}\), we take
\(P=P_{h^\star}\) to be uniform on the \(k\) labeled examples
\((x,h^\star(x))\) with \(x\in A\cup B\).

As a simple illustration of Property~\ref{prop:uniform}, let us see why
there are many such \(A,B\) pairs, so that we are drawing from a large family of
realizable distributions. Build the two cliques one vertex at a time.
To add a vertex to either clique, require it to be adjacent to every
vertex already in that clique and to none in the other. Continue until
both cliques have size \(k/2\). Before each addition, fewer than \(k\)
vertices have been chosen, so Property~\ref{prop:uniform} guarantees many
choices for the next vertex.

\paragraph{List reconstruction.}
We now describe how the attacker uses the learner's output to produce a short list of vertices that intersects the training sample with substantial probability when the target distribution is drawn as above. The attacker knows the learning algorithm and the procedure for drawing the target distribution, and sees the learner's output hypothesis \(g\). It sees neither the particular target distribution drawn nor the training sample.

An accurate learner typically outputs a predictor with small population
loss. This suggests the question that guides the reconstruction: given
\(g\), for which training samples would \(g\) have small population loss on
average? In other words, given a candidate sample \(S\),
how well would we expect \(g\) to perform on a fresh example, averaging
over the distributions that could have generated \(S\)?

Call a sample \(S\) of size \(n\) \emph{good for \(g\)} if the expected test error of \(g\) conditioned on \(S\) is below a sufficiently small constant.

For a labeled sample \(S=((x_i,y_i))_{i=1}^n\), let
\(\bar S=\{x_i:i\in[n]\}\) be the set of vertices appearing in \(S\),
with labels and repetitions discarded. For a fixed predictor \(g\), let
\[
  \mathcal S_g = \{\bar S : S\text{ is a sample of size }n\text{ that is good for }g\}.
\]
A \emph{matching} in \(\mathcal S_g\) is a subfamily of pairwise disjoint vertex sets. \emph{The key combinatorial fact is that every matching in \(\mathcal S_g\) has fewer than \(2^n\) sets} (Lemma~\ref{lem:disjoint-samples-error}).

How does this bound help the attacker? The attacker takes a maximal matching and returns the union of its sets as the list~\(T(g)\). Since each set has at most \(n\)
vertices, the list has fewer than~\(n2^n\) vertices. Although this bound is exponential in the sample size, it depends only on \(n\). The graph can be arbitrarily large, so the list can be much smaller than the graph. By maximality it
meets every member of \(\mathcal S_g\), since any set it missed could be
added. Because the learner is accurate, its training sample \(S\) is likely to be good for its output \(g\). Whenever this happens, \(T(g)\) intersects \(\bar S\).

\paragraph{Why the matching is small.}
We want to show that one predictor \(g\) cannot be good for too many data sets whose vertex sets are pairwise disjoint. To do so, we define a random variable and bound its second moment in two ways: Property 1 gives an upper bound, while the fact that \(g\) is good for every data set in the matching gives a lower bound. Comparing these bounds gives the desired bound on the size of the matching.

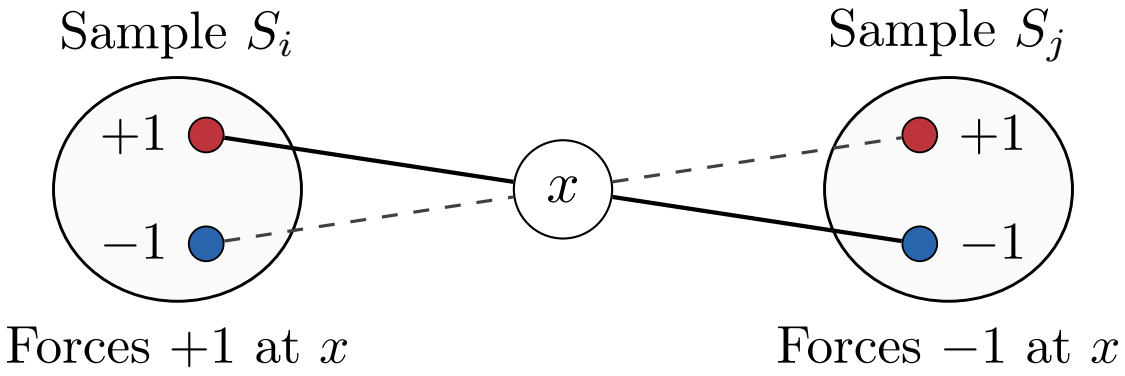
\begin{figure}[!t]
\begingroup\color{black}
\centering
\definecolor{conflictpositive}{RGB}{190,52,61}
\definecolor{conflictnegative}{RGB}{40,101,173}
\begin{tikzpicture}[
 draw=black,text=black,every node/.style={font=\small},
 vertex/.style={circle,draw=black,line width=.35pt,inner sep=0pt,minimum size=2.3mm},
 edge/.style={draw=black,line width=.8pt},
 nonedge/.style={draw=black!75,line width=.6pt,dashed}]
 \foreach \samplex/\samplenum in {-2.55/i,2.55/j} {
   \draw[fill=black!2,line width=.55pt] (\samplex,0) ellipse (.82 and .74);
   \node at (\samplex,1.02) {Sample \(S_{\samplenum}\)};
 }
 \node[vertex,fill=conflictpositive,label=left:\(+1\)] (p1) at (-2.36,.36) {};
 \node[vertex,fill=conflictnegative,label=left:\(-1\)] (m1) at (-2.36,-.36) {};
 \node[vertex,fill=conflictpositive,label=right:\(+1\)] (p2) at (2.36,.36) {};
 \node[vertex,fill=conflictnegative,label=right:\(-1\)] (m2) at (2.36,-.36) {};
 \node[circle,draw,fill=white,inner sep=0pt,minimum size=6.5mm,font=\normalsize]
   (x) at (0,0) {\(x\)};
 \draw[edge] (p1) -- (x);
 \draw[nonedge] (m1) -- (x);
 \draw[nonedge] (x) -- (p2);
 \draw[edge] (x) -- (m2);
 \node at (-2.55,-1.04) {Forces \(+1\) at \(x\)};
 \node at (2.55,-1.04) {Forces \(-1\) at \(x\)};
\end{tikzpicture}
\caption{Two disjoint samples can force opposite labels at the same vertex. Here \(S_i\) forces \(x\) to be positive, while \(S_j\) forces it to be negative. By Property~\ref{prop:uniform}, a uniformly drawn vertex \(x\) outside \(\bar S_i\cup\bar S_j\) exhibits this particular pair of forcing patterns with probability approximately \(2^{-(|\bar S_i|+|\bar S_j|)}\). Solid lines show edges and dashed lines show nonedges.}
\label{fig:extension-conflict}
\endgroup
\end{figure}

Let us describe the random variable. Fix a matching of size \(M\) in \(\mathcal S_g\). Choose labeled samples \(S_1,\ldots,S_M\), each of size \(n\) and good for \(g\), so that \(\{\bar S_1,\ldots,\bar S_M\}\) is the chosen matching.
 For \(x\notin\bar S_i\), we say that \(S_i\) \emph{forces \(x\) to be positive} if \(x\) is adjacent to every positive vertex in~\(S_i\) and to none of its negative vertices. We say that \(S_i\) \emph{forces \(x\) to be negative} if \(x\) is adjacent to every negative vertex in \(S_i\) and to none of its positive vertices. Thus, if \(x\) occurs as a test point after~\(S_i\), its label must be positive when \(S_i\) forces it to be positive, and negative when \(S_i\) forces it to be negative.
Figure~\ref{fig:extension-conflict} illustrates how two disjoint samples can force opposite labels at the same vertex.

The random variable is defined as follows. Draw a single vertex \(X\) uniformly from the graph and define
\[
Z_i(X)=
\begin{cases}
  1/p_i, & \text{if }S_i\text{ forces }X\text{ to be positive},\\
 -1/p_i, & \text{if }S_i\text{ forces }X\text{ to be negative},\\
  0,     & \text{otherwise},
\end{cases}
\qquad p_i=2^{1-|\bar S_i|}.
\]
Think of \(Z_i(X)\) as the vote cast by \(S_i\) at \(X\). Its sign is the forced label, and it is zero if \(S_i\) does not force a label. By Property 1, each forcing pattern occurs on roughly a \(2^{-|\bar S_i|}\) fraction of vertices. Dividing by \(p_i\) compensates for how rarely \(S_i\) casts a vote. We study the second moment of \(Z(X)=\sum_{i=1}^M Z_i(X)\).

\smallskip
\noindent\textbf{Upper bound.} For \(i\ne j\), the vertex sets \(\bar S_i\) and \(\bar S_j\) are disjoint. Prescribing one forcing pattern for each data set therefore specifies a single adjacency pattern on their union. If the adjacency pattern on the union were exactly uniform, the two votes would be independent and each would have mean zero for a vertex drawn outside the union. This would give \(\mathbb E[Z_iZ_j]=0\), since the product is zero on the union itself. Property~\ref{prop:uniform} gives nearly uniform patterns, so instead \(\lvert\mathbb E[Z_iZ_j]\rvert\le\nu\). For the diagonal terms, the probability of a nonzero vote is at most \((1+\nu)p_i\), so \(\mathbb E[Z_i^2]\le(1+\nu)/p_i\le(1+\nu)2^{n-1}\). Expanding the square gives
\[
\mathbb E[Z(X)^2]\le (1+\nu)M2^{n-1}+\nu M(M-1).
\]

\smallskip
\noindent\textbf{Lower bound.} Since \(S_i\) is good for \(g\), we show that \(g\) agrees with the forced label on most vertices where \(S_i\) forces a label.
In more detail, consider the product \(g(X)Z_i(X)\). That product is positive when \(g(X)\) agrees with the forced label, negative on disagreement, and zero when \(S_i\) does not vote. We show that \(\mathbb E[g(X)Z_i(X)]\ge c\) for some constant \(c>0\).

Because the same predictor \(g\) is good for all \(M\) data sets, these expectations add to give \(\mathbb E[g(X)Z(X)]\ge cM\). The expected square is at least the square of the expectation, and multiplying by \(g(X)\) does not change the square. Thus
\[
\mathbb E[Z(X)^2]
= \mathbb E[(g(X)Z(X))^2]
\ge \bigl(\mathbb E[g(X)Z(X)]\bigr)^2
\ge c^2M^2.
\]
With \(c=3/4\) and \(\nu<1/64\), as in the full proof, comparing the
two bounds gives \(M<2^n\).

\smallskip
\noindent\textbf{Wrap-up.}
A sufficiently accurate learner typically receives a training sample that is good for its output hypothesis. Whenever this happens, the short list reconstructed from that hypothesis intersects the training sample, so reconstruction succeeds with high probability. In contrast, Lemma~\ref{lem:multiplicity-hit-bound} shows that differential privacy keeps the probability of such an intersection low. These two bounds are incompatible, so a sufficiently accurate learner cannot be differentially private.

\subsubsection{Disambiguation}

Our goal is to show that, for our choice of graph \(G\) on \(N\)
vertices, every total disambiguation \(\cD\) of \(\cH_G\) has VC
dimension \(\Omega(\log N)\). We will find a clique of size
\(2r=\Theta(\log N)\) on which \(\cD\) realizes \(2^{\Omega(r)}\)
distinct labelings. The Sauer--Shelah--Perles lemma then gives
the desired lower bound.

To find such a clique, we construct a bipartite graph with a left
and a right copy of every \(2r\)-clique of \(G\). Join \(Q\) on the
left to \(R\) on the right if their intersection \(C=Q\cap R\) has
size \(r\) and no edge of \(G\) joins \(Q\setminus R\) to
\(R\setminus Q\). Each edge \(e=(Q,R)\) naturally corresponds to
a partial hypothesis \(h_e\in\cH_G\), positive on \(Q\setminus R\),
negative on \(R\setminus Q\), and undefined elsewhere. Since \(\cD\)
disambiguates \(\cH_G\), we can fix an extension \(g_e\in\cD\)
of \(h_e\) for each edge.

\paragraph{The obstacle to disambiguation.}
The difficulty lies precisely in having to assign labels to
the vertices of \(C\). Although \(h_e\) imposes no constraints
on these labels, every choice of a label reveals information
about the intersection at one of the two endpoints.

Indeed, suppose we know \(Q\) and its labeling by \(g_e\), but
do not know its neighbor \(R\). Every negative vertex of \(Q\)
must belong to \(C\), since \(g_e\) is positive on \(Q\setminus R\).
Similarly, looking from \(R\), every positive vertex of \(R\)
must belong to \(C\). These two sets partition \(C\), so at
one endpoint the labeling identifies at least \(r/2\) vertices
of the intersection. Direct the edge toward that endpoint,
breaking ties arbitrarily.

\paragraph{How a labeling restricts the possible neighbors.}
Fix a left clique \(Q\) and a labeling \(f\) induced by an
incoming edge. Every neighbor \(R\) whose edge is directed
toward \(Q\) and induces \(f\) on \(Q\) must contain the same
set of at least \(r/2\) negative vertices.

For example, if \(Q\) has six vertices and \(f\) labels two
of them negative, then an intersection of size three must
contain both of these vertices. This leaves only four choices
for the third vertex. Thus, of the twenty possible intersections,
at most four can arise from incoming edges inducing \(f\).

In general, each prescribed vertex reduces the number of
possible halves by a factor of at least two, leaving at most
a \(2^{-r/2}\) fraction of all halves of \(Q\).

However, many different neighbors \(R\) of \(Q\) can give rise
to the same intersection \(Q\cap R\). To rule out the possibility
that these few intersections account for a large fraction of
all neighbors, we use Property~\ref{prop:uniform}. It ensures that every half of \(Q\) occurs as the intersection
with nearly the same number of neighbors. Indeed, we can
construct each neighbor one vertex at a time, and the number
of choices at each step is nearly independent of which half
we prescribed.

Thus the incoming edges inducing \(f\) account for only an
exponentially small fraction of all edges incident to \(Q\).
The same argument applies to a right clique by considering
its positive vertices.

\paragraph{Finding a clique with many labelings.}
Since every edge points toward exactly one of its two endpoints,
some clique of positive degree receives at least half of its
incident edges. Group its incoming edges according to the
labeling they induce on this clique. Together, these groups
account for at least half of all incident edges, while each
individual group accounts for only an exponentially small
fraction of them. Thus \(\cD\) must realize exponentially many
distinct labelings on this clique
(Section~\ref{sec:finite-vc-disambiguation}).

\section{Preliminaries}
\label{sec:preliminaries}

\subsection{Partial concepts and disambiguation}
A concept assigns labels to points of a domain \(X\). A total
concept assigns a label in \(\mathcal Y\) to every point, and a total
concept class is a family \(\cH\subseteq\mathcal Y^X\).
A partial class \(\cH\subseteq(\mathcal Y\cup\{\star\})^X\)
also permits the undefined value \(\star\notin\mathcal Y\).
The support of \(h\) is \(\supp(h)=\{x:h(x)\ne\star\}\).
For binary classes, \(\mathcal Y=\{-1,+1\}\).

A total class \(\cD\subseteq\mathcal Y^X\) \emph{disambiguates}
\(\cH\) if every \(h\in\cH\) has an extension \(g\in\cD\),
that is, \(g(x)=h(x)\) for all \(x\in\supp(h)\).
When every \(h\in\cH\) has finite support, this definition
agrees with that of Alon et al.~\cite[Definition~9]{AHHM}.
In the multiclass and list learning constructions, we view the binary
labels as a subset of the larger label space \(\mathcal Y\).

\paragraph{VC dimension.}
Let \(\cH\) be a partial or total binary class. We say that
\(\cH\) \emph{shatters} a finite set \(U\subseteq X\) if, for every
labeling \(y:U\to\{-1,+1\}\), some \(h\in\cH\) is defined on all
of \(U\) and satisfies \(h(x)=y(x)\) for every \(x\in U\).
Its VC dimension \(\VC(\cH)\) is the largest size
of a shattered set, or infinity if such sets are arbitrarily large.

\subsection{PAC learning}
\label{sec:pac-learning}
In probably approximately correct (PAC) learning, the learner uses a
sample of labeled examples to predict accurately on fresh examples from
the same distribution \(P\) on \(X\times\mathcal Y\). We call \(P\)
\emph{realizable} by \(\cH\) if some target \(h\in\cH\) satisfies
\(h(x)=y\) for \(P\)-almost every \((x,y)\). When \(h\) is partial, the sampled
points therefore lie in \(\supp(h)\) almost surely.

For a labeled sample \(S=((x_i,y_i))_{i=1}^n\), let
\[
  \bar S=\{x_i:i\in[n]\}
\]
be the set of distinct points in \(S\).
We write \(S\sim P^n\) when the \(n\) examples are drawn independently
from \(P\). A sample is \emph{consistent} with \(h\) if \(h(x_i)=y_i\) for every
\(i\), and \emph{realizable} by \(\cH\) if it is consistent with some
\(h\in\cH\).

The learner \(F\) returns a total predictor \(F(S):X\to\mathcal Y\),
which may lie outside \(\cH\).
Its internal randomness is independent of the training and test examples.
For a total class \(\cH\), the learner is \emph{proper} if it always
returns a member of \(\cH\). Throughout, we assume that the predictors
and hypothesis-selection maps used by our learners are measurable.

Write \(\operatorname{err}_P(g)=\Prob_{(x,y)\sim P}[g(x)\ne y]\)
for the error of a predictor \(g\). A learner is
\emph{\((\alpha,\beta)\)-accurate} on \(n\) examples if, for every
realizable \(P\),
\[
  \Prob_{S\sim P^n,F}[\operatorname{err}_P(F(S))>\alpha]\le\beta.
\]
Its probability of mislabeling an independent test example from \(P\)
is then at most \(\alpha+\beta\). The class \(\cH\) is \emph{PAC
learnable} if, for every \(\alpha,\beta\in(0,1)\), some learner is
\((\alpha,\beta)\)-accurate at a finite sample size independent of \(P\).

\newtheorem*{paccharacterization}{Theorem}
\begin{paccharacterization}[PAC learnability]
A total or partial binary class \(\cH\) is PAC learnable if and only if
\(\VC(\cH)<\infty\).
\end{paccharacterization}
\noindent
\hypertarget{fact:proper-vc}{For total binary classes}, the classical
VC bounds~\cite{VC1971} also give a deterministic proper learner using
\(O(d+1)\) examples at fixed \(\alpha,\beta\), where
\(d=\VC(\cH)\)~\cite[Theorem~2.1(ii)(a)]{BEHW1989}.
Alon et al.~\cite[Theorem~3]{AHHM} proved the characterization for
partial binary classes.

\subsection{Online learnability and Littlestone dimension}
\label{sec:online-learning}
In online learning, an adversary presents points one at a time.
The learner predicts each label before it is revealed.
A class \(\cH\) is \emph{online learnable} if there exist a deterministic
learner and a finite \(M\) such that the learner makes at most \(M\)
mistakes on every finite sequence realizable by \(\cH\).

\paragraph{Littlestone dimension.}
Consider a binary tree with all leaves at depth \(d\). Each internal node
carries a point \(x\in X\), and its two outgoing edges carry distinct
labels from \(\mathcal Y\). The class \(\cH\) \emph{shatters} the tree
if, for every root-to-leaf path, some \(h\in\cH\) assigns each point on
the path the label of the edge taken there. The \emph{Littlestone dimension}
\(\LD(\cH)\) is the largest depth of a tree shattered by \(\cH\), or
infinity if the depths of such trees are unbounded.

\newtheorem*{onlinecharacterization}{Theorem}
\begin{onlinecharacterization}[Online learnability]
\hypertarget{fact:online-mistake-bound}{A partial binary class} or a
total multiclass class \(\cH\) is online learnable if and only if
\(\LD(\cH)<\infty\). In that case, the least
possible mistake bound is \(\LD(\cH)\).
\end{onlinecharacterization}
\noindent
Littlestone~\cite{Littlestone1988} proved the total binary case,
Daniely et al.~\cite[Theorem~24]{DSBSS2015} the total multiclass case,
and Alon et al.~\cite[Theorem~47]{AHHM} the partial binary case.

\subsection{Differential privacy}

Differential privacy limits how much replacing one training example can
change the probability of any output event. The bound allows a
multiplicative factor of \(e^\epsilon\) and an additive slack of \(\delta\).

\begin{definition}[Differential privacy]
\label{def:privacy}
Two samples \(S,S'\in(X\times\mathcal Y)^n\) are \emph{neighbors}
if they differ by replacing one labeled example.
For \(\epsilon,\delta\ge0\), an algorithm \(A\) is
\emph{\((\epsilon,\delta)\)-differentially private} if, for all
neighboring samples \(S,S'\) and every measurable output event \(O\),
\[
 \Prob_A[A(S)\in O]
 \le e^\epsilon\Prob_A[A(S')\in O]+\delta.
\]
Here the two samples are fixed and the probabilities are over \(A\)'s
randomness. The requirement includes unrealizable datasets.
Privacy is \emph{pure} if \(\delta=0\) and \emph{approximate}
if \(\delta>0\)~\cite[Definition~1]{BNS2013}.
\end{definition}

At a fixed sample size, a private PAC learner must satisfy
both differential privacy and PAC accuracy~\cite[Definition~5]{BNS2013}.
\begin{definition}[Approximate private PAC learnability]
\label{def:private-learnability}
A class is \emph{approximately privately PAC learnable} if there
exist a learner \(F\) defined on all finite samples, a fixed
\(0<\epsilon\le1\), and a negligible function \(\delta(n)\), such that:
\begin{itemize}
\item for every \(n\), \(F\) is \((\epsilon,\delta(n))\)-private
on samples of size \(n\);
\item for every \(\alpha,\beta\in(0,1)\), \(F\) is
\((\alpha,\beta)\)-accurate on samples of size \(n\) for all
sufficiently large \(n\).
\end{itemize}
Here \emph{negligible} means that \(\delta(n)<n^{-c}\)
eventually for every fixed \(c>0\)
\cite[Section~3.3]{ABLMMequivalence}.
\end{definition}

When comparing domains of different sizes \(N\) under
negligible privacy slack, we fix \(\delta(n)\) independently of \(N\).
For example, one may take \(\delta(n)=e^{-\sqrt n}\).

\paragraph{Postprocessing.}
Applying a map to the output of an \((\epsilon,\delta)\)-private
algorithm using only that output and independent randomness preserves
\((\epsilon,\delta)\)-privacy~\cite[Proposition~2.1]{DworkRoth}.
In particular, replacing each undefined prediction \(\star\)
by a fixed label preserves privacy. It can only improve accuracy, since
\(\star\) counts as a mistake on every labeled example~\cite[proof of
Lemma~43]{AHHM}.

\subsection{List learning}
\label{sec:list-learning}

Fix \(k\ge1\) and a total class \(\mathcal C\subseteq\mathcal Y^X\)
with \(|\mathcal Y|\ge k+1\). A \(k\)-list predictor
\(L\colon X\to\binom{\mathcal Y}{k}\) assigns \(k\) distinct labels
to each point. Each example still carries a single label, and
realizability is as in Section~\ref{sec:pac-learning}. The list error is
\[
  \operatorname{err}_P(L)=\Prob_{(x,y)\sim P}[y\notin L(x)].
\]
Approximate private PAC \(k\)-list learnability is defined by
Definition~\ref{def:private-learnability} with this error and
list-valued predictors. In the online setting, the learner makes a
mistake whenever its list omits the revealed label.

\paragraph{\(k\)-Littlestone dimension.}
Consider a complete \((k+1)\)-ary tree of depth \(d\). Each internal
node carries a point of \(X\), and its \(k+1\) outgoing edges carry
distinct labels from \(\mathcal Y\). The class \(\mathcal C\) shatters
the tree if every root-to-leaf path is realized by some
\(h\in\mathcal C\), meaning that at each node on the path \(h\) assigns
the label of the edge taken there. The largest such depth is
\(\LD_k(\mathcal C)\). It equals the optimal worst-case mistake bound
for deterministic online \(k\)-list learning on realizable
sequences~\cite[Theorem~4]{MSTY2023}.

\paragraph{\(k\)-monotone dimension.}
The dimension \(\operatorname{MD}_k(\mathcal C)\) is the largest \(d\)
for which there exist distinct points \(x_1,\ldots,x_d\in X\) and a
linearly ordered set \((K,\preceq)\) of \(k+1\) labels from
\(\mathcal Y\) such that, for every \(y_1\preceq\cdots\preceq y_d\)
in \(K\), some \(h\in\mathcal C\) satisfies \(h(x_i)=y_i\) for all
\(i\)~\cite[Definition~3]{HMST2025}. The points and the ordered label
set are fixed across all these sequences. For \(k=1\) this gives
the threshold dimension \(\operatorname{MD}_1(\mathcal C)=\operatorname{TD}(\mathcal C)\).
We take either dimension to be infinite if the corresponding values
of \(d\) are unbounded.

\section{Separating online and private learning}
\label{sec:privacy}

Our main goal in this section is to prove Theorem~\ref{thm:privacy-partial},
which separates online and private learnability for partial binary classes.
The multiclass and list learning separations in
Theorems~\ref{thm:multiclass-privacy} and~\ref{thm:private-list-learning}
follow from the same construction.

We begin in Section~\ref{sec:random-target-experiment} with a sampling
experiment in which we choose a target at random and draw both the
training sample and a fresh test example from the uniform distribution
over its support. A key property of this experiment is that even after
observing the training sample, many unseen vertices remain comparably
likely to appear next. Lemma~\ref{lem:conditional-test-probabilities}
makes this precise by giving upper and lower bounds on their conditional
probabilities. Both bounds play a role in the proof.

In Section~\ref{sec:reconstruction}, we construct a short list of
vertices from the learner's output alone. We show that if the learner
is sufficiently accurate, the list contains a training vertex with
probability at least \(1/2\). In Section~\ref{sec:binary-privacy-bound},
we show that if the learner is \((1,1/(4n))\)-differentially private
on \(n\) examples, the probability of the same event is strictly less
than \(1/2\). We turn this contradiction into a proof of
Theorem~\ref{thm:privacy-partial} by taking a disjoint union of the
classes constructed for the different sample sizes.

Finally, we fill in the undefined labels of this partial class in two
different ways, first for multiclass learning
(Section~\ref{sec:multiclass-privacy}) and then for list learning
(Section~\ref{sec:private-list-learning}).

\subsection{A random hard distribution}
\label{sec:random-target-experiment}

Fix a training sample size \(n\ge1\), put \(k=512n\) and
\(\nu=1/(50k)\), and let \(G=(V,E)\) be a graph on \(N\ge2k\)
vertices with \((k,\nu)\)-uniform patterns
(Property~\ref{prop:uniform}). We call a target \(h_{A,B}\in\cH_G\)
\emph{balanced} if \(|A|=|B|=k/2\).
Such pairs of separated cliques exist. To add a vertex to either
clique, prescribe
edges to the vertices already in that clique and nonedges to the
vertices in the other. Each step prescribes a pattern on fewer than
\(k\) vertices, so uniform patterns ensure that there is a choice.

Choose \(h^\star\) uniformly from the balanced targets and let
\(P_{h^\star}\) be uniform on the \(k\) labeled examples on its
support. Draw the training sample
\(S\sim P_{h^\star}^n\) and an independent test pair
\((X_{\mathrm{test}},Y_{\mathrm{test}})\sim P_{h^\star}\) given
\(h^\star\). This draws one realizable distribution for both training
and testing. For a learner \(F\), its test error in this experiment is
\(\Prob[F(S)(X_{\mathrm{test}})\ne Y_{\mathrm{test}}]\), averaging over
the target, the examples, and the learner's randomness.

\paragraph{What does a sample tell us about the next example?}
Suppose we observe a sample \(S\) in our experiment,
without knowing the underlying target. For an unseen vertex \(a\) to
appear next with label \(\sigma\), it must be adjacent to every observed
vertex labeled \(\sigma\) and to none labeled \(-\sigma\). We say that
such a vertex \emph{matches the pattern for \(\sigma\) on \(S\)}.

If \(t=|\bar S|\le k/4\), roughly
\(N/2^t\) unseen vertices match each pattern by Property~\ref{prop:uniform}.
A key property of our experiment, established in the next lemma, is that
all these candidates are comparably likely to appear next.

This lets us reason about probabilities by counting
vertices. For accuracy, we count how many candidate vertices a predictor
misclassifies. For privacy, imagine hiding one training example. Given
the remaining sample, the hidden example has the same distribution as
a fresh test example. We can therefore use the same property to bound
the probability of guessing its vertex from a short list.

\begin{lemma}[Many comparably likely next examples]
\label{lem:conditional-test-probabilities}
Let \(S\) be a random sample of any fixed size from \(P_{h^\star}\),
and write \(t=|\bar S|\). If \(t\le k/4\) and an unseen vertex \(a\)
matches the pattern for \(\sigma\) on \(S\), then
\begin{equation}
\label{eq:conditional-test-probabilities}
 \frac{2^t}{8N}
 \le \Prob[\text{the next example is }(a,\sigma)\mid S]
 \le \frac{2^t}{N}.
\end{equation}
For the empty sample (\(t=0\)), there are no adjacency
constraints, so the bounds in~\eqref{eq:conditional-test-probabilities}
apply to both labels at every vertex.
\end{lemma}

\begin{proof}
Fix a sign \(\sigma\) and let \(L\) count the unseen
vertices matching its pattern. Since \(t\le k/4\), each consistent
target has between \(k/4\) and \(k/2\) unseen vertices of this sign.
The \(L\) matching pairs thus have total probability in \([1/4,1/2]\)
and average probability in \([1/(4L),1/(2L)]\).

All consistent targets remain equally likely, since
each draw, even a repeat, contributes the same factor \(1/k\) to
their likelihoods. Thus the probability of \((a,\sigma)\) is \(1/k\)
times the fraction of these targets labeling \(a\) by \(\sigma\).

Starting with the \(t\) distinct labeled vertices of \(S\)
and \((a,\sigma)\), add the remaining positive vertices, then the negative
ones. With \(j\) vertices in place, uniform patterns give between
\((1-\nu)(N-j)2^{-j}\) and \((1+\nu)(N-j)2^{-j}\) choices.
Every target is counted once per ordering of its remaining vertices
within each sign, with the same multiplicity for every \(a\).
Consequently the ratio of the largest target count to the smallest
is at most
\[
 \left(\frac{1+\nu}{1-\nu}\right)^{k-t-1}
 \le \frac{1}{1-2k\nu}
 = \frac{25}{24}<\frac43,
\]
where the inequality follows from Bernoulli's inequality.
Thus, for a fixed sign, the conditional probabilities
of any two matching pairs differ by a factor of at most \(25/24\).
Each pair's probability is therefore between \(3/(16L)\) and \(2/(3L)\).
Applying uniform patterns on \(\bar S\) and using \(t\le N/8\) and
\(\nu\le1/8\) gives
\[
 \frac{2N}{3\cdot 2^t}\le L\le\frac{3N}{2\cdot 2^t}.
\]
Substitution proves~\eqref{eq:conditional-test-probabilities}.
\end{proof}

\subsection{Constructing a hitting set from the learner's output}
\label{sec:reconstruction}

In the experiment of Section~\ref{sec:random-target-experiment}, our
reconstruction attack uses only the learner's output \(g=F(S)\) to
construct a set \(T(g)\) of fewer than \(n2^n\) vertices. The
attack succeeds if \(T(g)\) contains even one training vertex.
Corollary~\ref{cor:small-hitting-set} shows that a test error of at
most \(1/128\) guarantees success with probability at least \(1/2\).
In Section~\ref{sec:binary-privacy-bound}, we show that this contradicts
\((1,1/(4n))\)-differential privacy.

\paragraph{The reconstruction attack.}
The attacker considers all possible training samples after which \(g\)
would predict the next label accurately. It selects samples one at a
time, keeping their vertex sets pairwise disjoint, until no further
sample can be added. The selected vertex sets form a maximal matching,
and their union is \(T(g)\).

For a fixed total binary predictor \(g\), we call a possible sample
\(s\) of size \(n\) \emph{good for \(g\)} if
\[
 \Prob[g(X_{\mathrm{test}})\ne Y_{\mathrm{test}}\mid S=s]<\frac{1}{64}.
\]
Here we average over the targets that could have generated \(s\) and
a fresh test example from the chosen target. Thus the attacker can
identify all good samples from \(g\), the graph, and the sampling
procedure without knowing the actual target or training sample.

The set \(T(g)\) is a \emph{hitting set} for the family
\(\mathcal S_g=\{\bar s:s\text{ is good for }g\}\) from the proof
overview. Indeed, any member of \(\mathcal S_g\) missed by \(T(g)\)
could be added to the matching, contradicting maximality.
The attack therefore succeeds whenever \(S\) is good for \(F(S)\).
Each set in the matching contributes at most \(n\) vertices to \(T(g)\),
so it remains to bound the size of the matching.

\paragraph{Why is the matching small?}
Even samples with disjoint vertex sets can have many possible next
vertices in common. If an unseen vertex \(x\) matches the pattern for
\(\sigma\) on \(S\), then \(x\) can appear next after \(S\) only with
label \(\sigma\). We say that \(S\)
forces the label \(\sigma\) at \(x\). Two disjoint samples can force
opposite labels at the same vertex (Figure~\ref{fig:extension-conflict}).
For one of the two
samples, \(g\) must then err whenever \(x\) appears next. By the lower
bound in Lemma~\ref{lem:conditional-test-probabilities}, too many such
disagreements would prevent both samples from being good for \(g\).
A single pair of samples may conflict too rarely for this to happen.
In Lemma~\ref{lem:disjoint-samples-error} below, we formalize this
argument and prove that in a sufficiently large family of disjoint
samples, these conflicts force \(g\) to have conditional test error
at least \(1/64\) for some sample.

\begin{lemma}[Bounding the number of disjoint good samples]
\label{lem:disjoint-samples-error}
Let \(S_1,\ldots,S_M\) be samples of size \(n\) whose vertex sets
\(\bar S_1,\ldots,\bar S_M\) are pairwise disjoint. If all \(M\) samples
are good for the same total binary predictor \(g\), then \(M<2^n\).
\end{lemma}

\begin{proof}
Assume \(M\ge1\). Let \(t_i=|\bar S_i|\) count the distinct vertices in
\(S_i\). Draw a single vertex \(X\) uniformly from \(V\) and define
\[
 Z_i(X)=
 \begin{cases}
   1/p_i, & \text{if \(S_i\) forces \(X\) to be positive},\\
  -1/p_i, & \text{if \(S_i\) forces \(X\) to be negative},\\
   0, & \text{otherwise},
 \end{cases}
 \qquad p_i=2^{1-t_i}.
\]
Think of \(Z_i(X)\) as the vote cast by
\(S_i\) at \(X\). Its sign is the forced label, and it is zero when
\(S_i\) does not force a label.

Why divide by \(p_i\)? Let \(a_i\) count the vertices where \(S_i\)
forces a label. Since \(t_i\ge1\), the two signs specify distinct patterns.
By Property~\ref{prop:uniform}, each occurs on a fraction between
\((1-\nu)2^{-t_i}\) and \((1+\nu)2^{-t_i}\) of the \(N-t_i\) unseen
vertices. Thus \(a_i\approx Np_i\), so the weight \(1/p_i\) per vote
makes \(\E|Z_i(X)|\) close to one. Indeed,
\[
 (1-\nu)(1-t_i/N)\le\E|Z_i(X)|=\frac{a_i}{Np_i}
 \le (1+\nu)(1-t_i/N).
\]

Now add the votes, \(Z(X)=\sum_{i=1}^M Z_i(X)\). For any prediction
\(g(x)\), the quantity \(g(x)Z(x)\) is the total weight of votes
agreeing with \(g(x)\) minus the total weight of votes disagreeing
with it. The largest such difference achievable by either prediction
is \(|Z(x)|\). If \(Z(x)=0\), either label disagrees with half the
total vote weight.

\paragraph{Accuracy forces a large imbalance.}
So far, we have considered a vertex
\(X\) drawn uniformly from \(V\). The accuracy guarantee, however,
concerns the distribution of the test vertex given that the training
sample is \(S_i\). We use Lemma~\ref{lem:conditional-test-probabilities} to
show that \(g\) agrees with the label forced by \(S_i\) at more than
\(9a_i/10\) vertices.

Each of the \(a_i\) vertices, paired with its forced label, is a
possible next example. Since
\(t_i\le n\le k/4\), Lemma~\ref{lem:conditional-test-probabilities}
gives each such example conditional probability at least
\(2^{t_i}/(8N)=1/(4Np_i)\). If \(g\) disagreed with the forced
label at \(a_i/10\) or more vertices, its conditional test error
would be at least
\[
  \frac{a_i}{10}\cdot\frac{1}{4Np_i}
  >\frac{1}{64},
\]
contradicting the assumption that \(S_i\) is good for \(g\).
Here we used \(a_i/(Np_i)>15/16\), which follows from the bound
above since \(\nu+t_i/N<1/16\).

Now return to the uniform vertex \(X\). The product \(g(X)Z_i(X)\)
is positive when \(g(X)\) agrees with the forced label, negative on
disagreement, and zero when \(S_i\) does not force a label. Since all
votes cast by \(S_i\) have the same weight,
\[
  \E[g(X)Z_i(X)]
  >\left(\frac{9}{10}-\frac{1}{10}\right)\E|Z_i(X)|
  >\frac45\cdot\frac{15}{16}=\frac34.
\]
Since the same \(g\) works for every sample and
\(g(x)Z(x)\le |Z(x)|\) at every vertex, summing gives
\[
 \E|Z(X)|\ge \E[g(X)Z(X)]
 =\sum_{i=1}^M\E[g(X)Z_i(X)]>\frac34 M.
\]

\paragraph{Uniform patterns limit the imbalance.}
For two samples with disjoint vertex sets, applying
Property~\ref{prop:uniform} to their union shows that the votes agree
almost as often as they disagree. To use this pairwise information, we
bound the average imbalance via the second moment. By Cauchy--Schwarz,
\[
 \bigl(\E|Z(X)|\bigr)^2\le \E[Z(X)^2]
 =\sum_i\E[Z_i(X)^2]+\sum_{i\ne j}\E[Z_i(X)Z_j(X)].
\]
For the diagonal terms, \(Z_i(x)^2=1/p_i^2\) at exactly \(a_i\) vertices,
so \(\E[Z_i(X)^2]=a_i/(Np_i^2)\le(1+\nu)/p_i\le(1+\nu)2^{n-1}\).

For \(i\ne j\), condition on \(X\) lying outside
\(\bar S_i\cup \bar S_j\). Since the two sets are disjoint, each of
the four pairs of signs specifies one pattern on \(t_i+t_j\le 2n\le k\)
vertices. By Property~\ref{prop:uniform}, the conditional probability
of each pair differs from \(2^{-t_i-t_j}=p_ip_j/4\) by at most
\(\nu p_ip_j/4\).

The product \(Z_i(X)Z_j(X)\) is \(1/(p_ip_j)\) for the two pairs
with equal signs and \(-1/(p_ip_j)\) for the two with opposite signs.
If each pair had probability exactly \(p_ip_j/4\), the two contributions
of \(1/4\) to the conditional expectation would cancel the two of
\(-1/4\). Each contribution changes by at most
\((\nu p_ip_j/4)/(p_ip_j)=\nu/4\) under the actual probabilities,
so the conditional expectation has absolute value at most \(\nu\).
The product vanishes on the union itself, so
\(\lvert\E[Z_i(X)Z_j(X)]\rvert\le\nu\) as well.

Combining the two bounds on the average imbalance gives
\[
 \frac{9}{16}M^2<\bigl(\E|Z(X)|\bigr)^2
 \le (1+\nu)M2^{n-1}+\nu M(M-1).
\]
Since \(\nu<1/64\), this gives \(M<\frac{1+\nu}{9/16-\nu}\,2^{n-1}<2\cdot 2^{n-1}=2^n\).
\end{proof}

\begin{corollary}
\label{cor:small-hitting-set}
Each total binary predictor \(g\) can be assigned a set \(T(g)\subseteq V\)
of size less than \(n2^n\) such that every possibly randomized learner
\(F\) with total binary outputs satisfies
\[
 \Prob[T(F(S))\cap \bar S\ne\varnothing]
 \ge 1-64\,\Prob[F(S)(X_{\mathrm{test}})\ne Y_{\mathrm{test}}].
\]
\end{corollary}

\begin{proof}
For each \(g\), fix a maximal family of good samples with pairwise
disjoint vertex sets and let \(T(g)\) be the union of those sets.
Lemma~\ref{lem:disjoint-samples-error} gives \(|T(g)|<n2^n\).
Every good sample meets \(T(g)\), since a disjoint one could be added
to the family. Thus whenever \(\bar S\) misses \(T(F(S))\), the
conditional test error of \(F(S)\) is at least \(1/64\).
Given \(S\), the learner's internal randomness is independent of the
test pair, so averaging over \(S\) and \(F(S)\) proves the bound.
\end{proof}

\subsection{Why frequent hits violate privacy}
\label{sec:binary-privacy-bound}

Let \(A\) run the learner \(F\) on the sample and return the
hitting set assigned to its output.
By Corollary~\ref{cor:small-hitting-set}, if \(F\) has test error at most
\(1/128\), the set \(A(S)\) has fewer than \(n2^n\) vertices
and hits the sample with probability at least \(1/2\). Why does this
violate privacy in our experiment?

Consider \(S=((X_j,Y_j))_{j=1}^n\) and fix a position \(i\). Form
\(S^{(i)}\) by replacing observation \(i\) with an independent draw
from its conditional distribution given the remaining sample \(S_{-i}\).
On both inputs we ask whether the output of \(A\) contains the
\emph{original} vertex \(X_i\).
If \(F\) is private, so is \(A\). We apply privacy to
this event for each fixed pair of samples and then average over the
samples. This limits how much larger \(\Prob[X_i\in A(S)]\) can be
than \(\Prob[X_i\in A(S^{(i)})]\).

Why is the second probability small? Given \(S_{-i}\), the new output
\(A(S^{(i)})\) is independent of \(X_i\).
Even after seeing this output, we still face the same problem
of guessing the next vertex after \(S_{-i}\). By
Lemma~\ref{lem:conditional-test-probabilities}, there are far more
comparably likely unseen candidates than the output can hold.

We formalize this intuition in Lemma~\ref{lem:multiplicity-hit-bound}.
Summing over positions and accounting for repeats, we show that under
\((1,1/(4n))\)-privacy \(A(S)\) hits the sample with probability strictly
less than \(1/2\), contradicting Corollary~\ref{cor:small-hitting-set}.

\Needspace{8\baselineskip}
\begin{lemma}[Privacy limits how often a small set hits the sample]
\label{lem:multiplicity-hit-bound}
Let \(S\) be a random labeled sample of size \(n\ge1\) on a finite
vertex set \(V\). Fix \(K\ge1\) and suppose that for every
\(T\subseteq V\) with \(|T|\le K\), every \(i\in[n]\), and every
possible value \(s\) of \(S_{-i}\),
\[
 \Prob[X_i\in T\mid S_{-i}=s]\le\frac{1+|T\cap \bar s|}{64n}.
\]
Then every \((1,1/(4n))\)-differentially private algorithm \(A\) that
outputs at most \(K\) vertices satisfies
\(\Prob[A(S)\cap \bar S\ne\varnothing]<1/2\).
\end{lemma}

\begin{proof}
Since the hypothesis counts distinct hits, we bound their expected
number \(H=\E|A(S)\cap \bar S|\). This also bounds the probability of
at least one hit.

Fix \(i\) and form \(S^{(i)}\) by replacing observation \(i\) with an
independent draw from its conditional distribution given \(S_{-i}\).
Write \(T_i=A(S^{(i)})\). Given \(S_{-i}\), the set \(T_i\) is independent
of \(X_i\). We can therefore condition on \(T_i=T\) and apply the
hypothesis to the fixed set \(T\). Averaging gives
\[
 \Prob[X_i\in T_i]
 \le \frac{1+\E|T_i\cap \overline{S_{-i}}|}{64n}
 \le \frac{1+H}{64n}.
\]
The last inequality holds because \(\overline{S_{-i}}\subseteq \overline{S^{(i)}}\)
and \(S^{(i)}\) has the same distribution as \(S\).

Now fix both samples and apply privacy to the event that the output
contains the original vertex \(X_i\). The samples differ in at most
one observation, so averaging over them gives
\[
 \Prob[X_i\in A(S)]\le e\,\Prob[X_i\in T_i]+\frac1{4n}
 \le \frac{e(1+H)}{64n}+\frac1{4n}.
\]
Summing over \(i\) counts each distinct hit at least once, so
\[
 H\le\sum_{i=1}^n\Prob[X_i\in A(S)]
 \le \frac e{64}(1+H)+\frac14.
\]
Rearranging gives \(H\le (16+e)/(64-e)<1/2\), as desired.
\end{proof}

\begin{corollary}[A lower bound on the test error of private learners]
\label{cor:finite-privacy}
In the experiment of Section~\ref{sec:random-target-experiment},
every \((1,1/(4n))\)-private learner on \(n\) examples has test error
greater than \(1/128\).
\end{corollary}

\begin{proof}
We verify the hypothesis of Lemma~\ref{lem:multiplicity-hit-bound}
for \(K=n2^n\). Given \(S_{-i}=s\), the omitted pair has the law of
the next example after \(s\), since the observations are i.i.d.\ given
the target. Each vertex in \(\bar s\) belongs to every consistent target
and hence has probability \(1/k\) of being \(X_i\). For each unseen
vertex, summing the upper bound in
Lemma~\ref{lem:conditional-test-probabilities} over both labels gives
at most \(2^{|\bar s|+1}/N\le 2^n/N\).

All \(2^k\) patterns on any \(k\) vertices must occur by
Property~\ref{prop:uniform}, so \(N-k\ge 2^k\). Thus for any \(T\)
with \(|T|\le n2^n\),
\[
 \Prob[X_i\in T\mid S_{-i}=s]
 \le \frac{|T\cap \bar s|}{k}+\frac{|T\setminus \bar s|\,2^n}{N}
 \le \frac{|T\cap \bar s|}{512n}+\frac{n2^{2n}}{2^{512n}}
 \le \frac{1+|T\cap \bar s|}{64n}.
\]

If \(F\) is \((1,1/(4n))\)-private, so is \(A(S)=T(F(S))\) by
postprocessing~\cite[Proposition~2.1]{DworkRoth}. Its output has fewer
than \(K\) vertices, so Lemma~\ref{lem:multiplicity-hit-bound} gives
\(\Prob[A(S)\cap \bar S\ne\varnothing]<1/2\).
By Corollary~\ref{cor:small-hitting-set}, this probability would be at
least \(1/2\) if \(F\) had test error at most \(1/128\).
\end{proof}

\paragraph{One class for all sample sizes (proof of Theorem~\ref{thm:privacy-partial}).}
Corollary~\ref{cor:finite-privacy} allows the graph to
depend on the sample size. To obtain a single class, we give each sample
size its own block. For every \(n\ge1\), choose a finite graph \(G_n\)
on a fresh set of vertices \(V_n\) satisfying the assumptions of
Section~\ref{sec:random-target-experiment} for \(n\) examples.
Corollary~\ref{cor:half-log-patterns} guarantees that such graphs exist.
Appendix~\ref{app:infinite-vc-disambiguation} shows how to choose them
so that the same class also gives the disambiguation separation.

On \(X=\bigsqcup_{n\ge1}V_n\), extend each hypothesis
in \(\cH_{G_n}\) by \(\star\) outside \(V_n\) and let \(\cH\) be the
union of the resulting classes. The first labeled example identifies
the target's block and, by Lemma~\ref{lem:dimensions}, determines every
subsequent label on its support. Thus one mistake suffices. Since both
signs are possible at any vertex, \(\LD(\cH)=1\).

Now suppose \(\cH\) admits an approximately private PAC
learner. For all sufficiently large \(n\), it is
\((1/1000,1/1000)\)-accurate and, since its privacy slack is negligible,
\((1,1/(4n))\)-private. At sample size \(n\), these guarantees must hold
in particular on \(V_n\). Every target in \(\cH_{G_n}\) extends to a member
of \(\cH\), and restricting the output predictor to \(V_n\) preserves
privacy. The learner's expected test error is therefore at most
\(1/1000+1/1000=1/500\) for each balanced target and hence also for a
random target on \(V_n\). This contradicts the lower bound of \(1/128\)
in Corollary~\ref{cor:finite-privacy}.

For almost every \(N\)-vertex graph \(G\), the optimal sample threshold
for learning \(\cH_G\) under the same privacy and accuracy guarantees
is \(\Theta(\log N)\) (Appendix~\ref{app:quantitative-privacy}).

\Needspace{12\baselineskip}
\subsection{The multiclass separation}
\label{sec:multiclass-privacy}

We now turn to Theorem~\ref{thm:multiclass-privacy}. Its first assertion,
proved in Appendix~\ref{app:multiclass-ld-one}, shows that every total
multiclass class of Littlestone dimension at most one is approximately
privately PAC learnable. We use the partial class from
Theorem~\ref{thm:privacy-partial} to show that this guarantee can fail
already at dimension two.

\paragraph{The construction.}
Recall the free
disambiguation~\cite{PabbarajuALT2024,HannekeMoranWaknineCOLT2024}.
For any binary partial class \(\cH\subseteq\{-1,+1,\star\}^X\),
give each \(h\in\cH\) a distinct new label \(u_h\notin\{-1,+1\}\),
called its \emph{tag}.
Define the total multiclass class \(\widetilde{\cH}=\{\widetilde h:h\in\cH\}\) by
\[
 \widetilde h(x)=
 \begin{cases}
 h(x),&x\in\supp(h),\\
 u_h,&x\notin\supp(h).
 \end{cases}
\]

\begin{lemma}
\label{lem:multiclass-lifting-dimension}
If \(\LD(\cH)\le d\) for an integer \(d\ge0\), then
\(\LD(\widetilde{\cH})\le d+1\).
\end{lemma}

\begin{proof}
An edge labeled \(u_h\) is consistent with at most one hypothesis,
so no further branching can follow it in a shattered tree.
Thus a shattered tree of depth \(d+2\) for \(\widetilde{\cH}\)
would use only binary labels on its first \(d+1\) levels.
Truncating at depth \(d+1\) would give a tree shattered by
\(\cH\), a contradiction.
\end{proof}

\Needspace{9\baselineskip}
\begingroup
\newtheorem*{multiclassrestatement}{Theorem~\ref{thm:multiclass-privacy}}
\begin{multiclassrestatement}[second assertion]
There exists a total multiclass concept class of Littlestone
dimension two on a countably infinite label space that is not
approximately privately PAC learnable.
\end{multiclassrestatement}
\endgroup

\begin{proof}[Proof of the second assertion of Theorem~\ref{thm:multiclass-privacy}]
Apply the construction to the partial binary class \(\cH\) from
Theorem~\ref{thm:privacy-partial}. The label space of \(\widetilde{\cH}\)
is countably infinite because \(\cH\) is a countable union of finite classes and contains
infinitely many distinct singleton targets
(Appendix~\ref{app:infinite-vc-disambiguation}). Since \(\LD(\cH)=1\),
Lemma~\ref{lem:multiclass-lifting-dimension} gives \(\LD(\widetilde{\cH})\le2\).
It is easy to check that this bound is tight by exhibiting a shattered
tree of depth two (Appendix~\ref{app:multiclass-lifting-dimension}).

Suppose \(\widetilde{\cH}\) had an approximately private PAC learner.
Run it on binary examples. Every distribution realized by \(h\in\cH\)
is also realized by \(\widetilde h\), since their labels agree on
\(\supp(h)\). In the output predictor, map every tag to \(-1\) and
retain both binary labels. This postprocessing preserves privacy.
It cannot increase the error on binary examples because every tag
prediction was already wrong. We would thus obtain an approximately
private PAC learner for \(\cH\), contradicting Theorem~\ref{thm:privacy-partial}.
\end{proof}

For almost every \(N\)-vertex graph \(G\), the optimal sample threshold
for learning \(\widetilde{\cH}_G\) is again \(\Theta(\log N)\) under
the privacy and accuracy guarantees specified in
Appendix~\ref{app:multiclass-private-upper}.

\subsection{The list learning separation}
\label{sec:private-list-learning}

We now prove Theorem~\ref{thm:private-list-learning}.
Hanneke et al.~\cite{HMST2025} showed that finite \(\LD_k\) and
\(\operatorname{MD}_k\) are necessary for private PAC \(k\)-list
learning and asked whether they suffice. A different disambiguation
of the partial binary class \(\cH\) from Theorem~\ref{thm:privacy-partial} gives a
counterexample even when both dimensions are one.

\paragraph{The construction.}
Fix a list size \(k\ge2\), let \(D\) be a set of \(k-1\) new labels, and set
\(\mathcal Y=\{-1,+1\}\cup D\).
For each \(h\in\cH\), form \(f\colon X\to\mathcal Y\) as follows.
At each \(x\in X\), choose any label from \(D\) or, if \(h\) is defined
at \(x\), keep \(h(x)\). The class \(\mathcal C_k\) consists of
all such \(f\).

The signs retained by \(f\) define a restriction of \(h\) that belongs
to \(\cH\), since the two cliques remain separated when we remove
vertices. Thus for \(k=2\) we obtain
the minimal disambiguation of \(\cH\)~\cite[Definition~18]{HannekeMoranWaknineCOLT2024},
in which every star is replaced by the same new label.

\Needspace{8\baselineskip}
\begin{lemma}
\label{lem:list-dimensions}
For every \(k\ge2\), the class constructed above satisfies
\(\LD_k(\mathcal C_k)=\operatorname{MD}_k(\mathcal C_k)=1\).
\end{lemma}

\begin{proof}
An online learner needs only the two lists
\[
 L_{+1}=D\cup\{+1\},\qquad L_{-1}=D\cup\{-1\}.
\]
Both lists cover every label in \(D\). Predict \(L_{+1}\) until the
first binary example \((x,y)\). From then on, predict \(L_y\) at \(x\)
and its neighbors and \(L_{-y}\) everywhere else. Indeed, two distinct
vertices with binary labels lie in the same graph block, and their
signs agree exactly when they are adjacent. Thus only the first binary
example can cause a mistake, proving \(\LD_k(\mathcal C_k)\le1\).

The same observation rules out \(\operatorname{MD}_k(\mathcal C_k)\ge2\).
In any ordering of \(\mathcal Y\), let \(\sigma\) be the earlier of
the two binary labels. A witnessing pair of vertices would have to
realize both \((\sigma,\sigma)\) and \((\sigma,-\sigma)\), since both
pairs are nondecreasing. But the first sign already determines the second.

Finally, at any vertex, singleton targets give both signs and the
construction allows every label in \(D\). Hence both dimensions
are at least one.
\end{proof}

\Needspace{10\baselineskip}
\begingroup
\newtheorem*{listrestatement}{Theorem~\ref{thm:private-list-learning}}
\begin{listrestatement}[restated]
For every \(k\ge2\), there exists a total concept class \(\mathcal C_k\)
on a countable domain with \(k+1\) labels such that
\[
  \LD_k(\mathcal C_k)=\operatorname{MD}_k(\mathcal C_k)=1,
\]
yet \(\mathcal C_k\) is not approximately privately PAC \(k\)-list learnable.
\end{listrestatement}
\endgroup

\begin{proof}[Proof of Theorem~\ref{thm:private-list-learning}]
Lemma~\ref{lem:list-dimensions} gives both dimension claims.
Fix \(n\ge1\) and let \(F\) be a \(k\)-list learner for \(\mathcal C_k\)
that is \((\alpha,\beta)\)-accurate on \(n\) examples for
\(\alpha=\beta=1/(1000k)\).

\paragraph{The reduction.}
We use \(F\) to construct a binary learner \(A\) for the experiment
of Section~\ref{sec:random-target-experiment} on the block \(V_n\) from
Appendix~\ref{app:infinite-vc-disambiguation}.
Here \(k\) denotes the list size. The balanced targets in the binary
experiment have support size \(512n\). We choose \(h^\star\) uniformly
from these targets in \(\cH_{G_n}\), then draw the \(n\) examples in
\(S\) and the test pair \((x,y)=(X_{\mathrm{test}},Y_{\mathrm{test}})\)
independently from \(P_{h^\star}\).

Why not simply run \(F\) on \(S\)? A list containing both signs
would always be correct. Instead, we give \(F\) a sample in which
each vertex of sign \(b\) receives a uniformly chosen label from
\(L_b=D\cup\{b\}\). Covering all \(k-1\) labels in \(D\) leaves
room for only one of the two signs \(-1\) and \(+1\).

Every such relabeling gives a realizable distribution. Fix one label
for each vertex in \(U=\supp(h^\star)\) as above. Each vertex either
keeps its sign or receives a label from \(D\), so assigning arbitrary
labels from \(D\) outside \(U\) gives a member of \(\mathcal C_k\).
It realizes the uniform distribution on the \(512n\) relabeled examples.

We implement this relabeling without knowing \(h^\star\).
Independently for each \(v\in V_n\), choose a function
\(R(v)\colon\{-1,+1\}\to\mathcal Y\) uniformly from the identity
and the \(k-1\) constant functions with values in \(D\).
We draw \(R\) independently of the target and sample, using the
same function for every occurrence of a vertex. This defines the map
\[
  S=((X_i,Y_i))_{i=1}^n
  \;\longmapsto\;
  \widetilde S=\bigl((X_i,R(X_i)(Y_i))\bigr)_{i=1}^n.
\]
Running \(F\) on \(\widetilde S\) with independent randomness gives
a list predictor \(L=F(\widetilde S)\). Since \(|D|=k-1\), every
\(L(v)\) contains at least one sign. We define \(g=A(S)\) by selecting
a sign \(g(v)\) from each \(L(v)\), breaking ties in a fixed way.

We first show that the original label \(y\) is the only sign in
\(L(x)\) with probability greater than \(127/128\). On this event
\(g(x)=y\), so \(A\) has test error below \(1/128\). We then show
that the map \(S\mapsto g\) inherits the privacy guarantee of \(F\).

\paragraph{Accuracy.}
To analyze \(F\), apply the same relabeling to the test pair and write
\(z=R(x)(y)\). We evaluate both predictors at the same vertex \(x\).
The list learner succeeds if \(z\in L(x)\), and the binary learner
succeeds if \(g(x)=y\).

For fixed \(h^\star\) and \(R\), the examples in \(\widetilde S\)
and the pair \((x,z)\) are i.i.d.\ draws from the realizable
distribution described above. Applying \(F\)'s accuracy guarantee
and averaging over \(h^\star\) and \(R\) gives
\[
  \Prob[z\notin L(x)]\le\alpha+\beta=\frac{1}{500k}.
\]

\Needspace{8\baselineskip}
Why does this force \(L(x)\) to equal \(L_y=D\cup\{y\}\) with high
probability? We now condition only on \(h^\star,S,x\), and \(L\), leaving
the choices of \(R\) at unseen vertices random. If \(x\notin \bar S\),
the input to \(F\) uses only the choices made at other vertices.
Thus \(R(x)\) is still uniform over the \(k\) functions, so \(z\)
is uniform on \(L_y\). The list \(L_y\) covers every possible value
of \(z\). Since the alphabet has size \(k+1\), every other \(k\)-list
omits exactly one label from \(L_y\) and incurs conditional error
exactly \(1/k\). It follows that
\[
  \Prob[L(x)\ne L_y,\ x\notin \bar S]
  = k\Prob[z\notin L(x),\ x\notin \bar S]\le\frac{1}{500}.
\]

Whenever \(L(x)=L_y\), its only sign is \(y\), so \(g(x)=y\).
Given \(h^\star\) and \(S\), the test vertex is uniform on the \(512n\)
vertices of \(U\) and hence repeats a training vertex with probability at most
\(n/|U|=1/512\). On the original binary test pair we therefore have
\[
  \Prob[g(x)\ne y]
  \le \Prob[L(x)\ne L_y]
  \le \Prob[x\in \bar S]+k\Prob[z\notin L(x)]
  \le \frac{1}{512}+\frac{1}{500}<\frac{1}{128}.
\]

\paragraph{Privacy.}
Suppose now that \(F\) is also \((1,1/(4n))\)-private.
For each fixed \(R\), changing one example of \(S\) changes at most
one example of \(\widetilde S\), even on unrealizable inputs.
Thus \(F\)'s privacy guarantee applies, and selecting signs from its
lists is postprocessing. Since \(A\) draws \(R\) independently of its
input, averaging over \(R\) preserves the same privacy guarantee.
This contradicts Corollary~\ref{cor:finite-privacy} for the binary
learner \(A\) in the experiment of Section~\ref{sec:random-target-experiment}.
An approximately private PAC \(k\)-list learner would satisfy both
guarantees for all sufficiently large \(n\), since its negligible
privacy slack would then be at most \(1/(4n)\).
\end{proof}

\section{An optimal disambiguation bound}
\label{sec:finite-vc-disambiguation}

In this section, we prove Theorem~\ref{thm:disambiguation} and
show that its lower bound is optimal up to a constant factor.
We then use a simple disjoint union argument to conclude that
there exists a partial class of Littlestone dimension one that
admits no total disambiguation of finite VC dimension.
Finally, we explain how our construction extends to arbitrary
Littlestone dimension.

\begingroup
\newtheorem*{disambiguationrestatement}{Theorem~\ref{thm:disambiguation}}
\begin{disambiguationrestatement}[restated]
For almost all graphs \(G\) on \(N\) vertices, every total disambiguation
of \(\cH_G\) has VC dimension \(\Omega(\log N)\).
\end{disambiguationrestatement}
\endgroup

\begin{proof}
In the appendix (Corollary~\ref{cor:half-log-patterns}), we show
that almost every graph on \(N\) vertices has \((3r,\nu)\)-uniform
patterns for
\[
  r=\lfloor(\log_2 N)/6\rfloor
  \qquad\text{and}\qquad
  \nu=\frac{1}{150r}.
\]
Fix a sufficiently large \(N\), a graph \(G\) on \(N\) vertices
with this property, and a total disambiguation \(\cD\) of \(\cH_G\).
We will find a \(2r\)-clique on which \(\cD\) realizes at least
\(2^{r/2}/4\) distinct labelings. The Sauer--Shelah--Perles lemma
will then give the desired lower bound on \(\VC(\cD)\).

\paragraph{A bipartite graph on cliques.}
We begin by constructing a bipartite graph whose edges represent
partial hypotheses in \(\cH_G\). Place a copy of every
\(2r\)-clique of \(G\) on each side. Join \(Q\) on the left to
\(R\) on the right if their intersection \(C=Q\cap R\) has size
\(r\) and no edge of \(G\) joins \(Q\setminus R\) to \(R\setminus Q\).
As in the proof overview, Property~\ref{prop:uniform} allows us
to construct such a pair one vertex at a time, since each step
prescribes a single adjacency pattern on fewer than \(3r\) vertices.

The two differences are separated cliques, so each edge
\(e=(Q,R)\) determines a partial hypothesis
\(h_e=h_{Q\setminus R,R\setminus Q}\in\cH_G\).
Fix an extension \(g_e\in\cD\) of each \(h_e\), so that
\[
  g_e|_{Q\setminus R}\equiv +1
  \qquad\text{and}\qquad
  g_e|_{R\setminus Q}\equiv -1.
\]
Each edge thus induces a labeling \(g_e|_Q\) on its left
endpoint and a labeling \(g_e|_R\) on its right endpoint.

\medskip
\noindent
The rest of the proof proceeds in three steps.
\begin{enumerate}
  \item We orient each edge toward an endpoint whose labeling
    identifies at least \(r/2\) vertices that the other clique
    must contain.

  \item We use uniform patterns to show that, at every clique,
    the incoming edges inducing any one labeling account for
    at most a \(2\cdot 2^{-r/2}\) fraction of all its incident
    edges.

  \item We find a clique receiving at least half of its
    incident edges. The preceding bound then forces at least
    \(2^{r/2}/4\) distinct labelings on this clique.
\end{enumerate}

\paragraph{Orienting the edges.}
Since \(g_e\) is positive on \(Q\setminus R\), every negative
vertex of \(Q\) must belong to \(C\). Similarly, every positive
vertex of \(R\) must belong to \(C\). These two sets partition
the intersection,
\[
  C
  =\{x\in Q:g_e(x)=-1\}
  \mathbin{\dot\cup}
  \{x\in R:g_e(x)=+1\}.
\]
Thus at one endpoint the labeling alone identifies at least
\(r/2\) vertices of the intersection. Direct \(e\) toward that
endpoint, breaking ties arbitrarily.

\paragraph{From a labeling to possible intersections.}
Fix a left clique \(Q\) and a labeling \(f\) of \(Q\) induced
by an incoming edge. We first bound the number of possible
intersections along incoming edges inducing \(f\).

Let \(t\) be the number of vertices of \(Q\) that \(f\) labels
negative. By the orientation rule, \(t\ge r/2\), and for every incoming
edge \(e=(Q,R)\) inducing \(f\), all \(t\) vertices lie in \(Q\cap R\).
The fraction of \(r\)-element subsets of \(Q\) containing them is
\begin{equation}
  \frac{\binom{2r-t}{r-t}}{\binom{2r}{r}}
  =\prod_{j=0}^{t-1}\frac{r-j}{2r-j}
  \le 2^{-t}\le 2^{-r/2}.
  \label{eq:halves-containing-trace}
\end{equation}

\paragraph{From intersections to edges.}
Could these few halves nevertheless account for a large fraction
of the edges incident to \(Q\)? Uniform patterns rule this out
by ensuring that every half of \(Q\) occurs as the intersection
with nearly the same number of neighbors.

Fix a half \(C\) of \(Q\) and let \(M_Q(C)\) be the number of
neighbors \(R\) satisfying \(Q\cap R=C\). We count these neighbors
by choosing the \(r\) vertices of \(R\setminus Q\) one at a time.

After \(j\) vertices have been chosen, the next vertex must be
adjacent to all of them and to every vertex of \(C\), and
nonadjacent to every vertex of \(Q\setminus C\).
This specifies one adjacency pattern on \(2r+j\) vertices.
By Property~\ref{prop:uniform}, the number of choices is
\[
  (1\pm\nu)(N-2r-j)2^{-(2r+j)}.
\]
Crucially, this estimate depends only on \(j\), regardless
of which half \(C\) we chose.

Multiplying over \(0\le j<r\) and dividing by \(r!\) to account
for the orderings of \(R\setminus Q\), we obtain
\begin{equation}
  \frac{\max_C M_Q(C)}{\min_C M_Q(C)}
  \le \left(\frac{1+\nu}{1-\nu}\right)^r<2.
  \label{eq:intersection-multiplicities}
\end{equation}

Thus each half occurs as the intersection with at most twice
the average number of neighbors. Together with
\eqref{eq:halves-containing-trace}, this shows that the incoming
edges inducing \(f\) account for at most a \(2\cdot 2^{-r/2}\)
fraction of all edges incident to \(Q\).
The same bound holds at every right clique by considering
the positive vertices of its labeling.

\paragraph{Finding a clique with exponentially many labelings.}
It remains to find a clique receiving a large fraction of its
incident edges. Since each edge contributes one to the total
indegree and two to the total degree, some clique of positive
degree receives at least half of its incident edges.

Fix such a clique \(Q\) and group its incoming edges according
to the restriction \(g_e|_Q\). Each group corresponds to a
distinct labeling of \(Q\) realized by \(\cD\) and accounts
for at most a \(2\cdot 2^{-r/2}\) fraction of all incident
edges. Since together these groups account for at least half
of the incident edges, we obtain
\[
  \frac12
  \le \frac{\deg^-(Q)}{\deg(Q)}
  \le \bigl|\{g|_Q:g\in\cD\}\bigr|
     \cdot 2\cdot 2^{-r/2}.
\]
Hence \(\cD\) realizes at least \(2^{r/2}/4\) distinct
labelings on \(Q\), as claimed.

Finally, if \(\VC(\cD)\le r/32\), the Sauer--Shelah--Perles
lemma~\cite{Sauer,Shelah1972} bounds the number of labelings
on any \(2r\) vertices by
\[
  \sum_{i=0}^{\lfloor r/32\rfloor}\binom{2r}{i}
  \le (64e)^{r/32}<2^{r/4},
\]
contradicting our lower bound for \(r>8\). Thus
\(\VC(\cD)>r/32=\Omega(\log N)\).
\end{proof}

\paragraph{A matching upper bound.}
For every graph \(G\) on \(N\) vertices, the class \(\cH_G\)
admits a total disambiguation of size at most \(N+1\).
For each vertex \(v\), take the predictor that is positive
precisely on \(v\) and its neighbors. For any target \(h_{A,B}\)
with \(A\ne\varnothing\), the predictor corresponding to any
\(v\in A\) extends \(h_{A,B}\), since \(A\) is a clique and
no edge joins \(A\) to \(B\). Adding the constant-negative
predictor covers all targets with \(A=\varnothing\).
The resulting disambiguation has VC dimension at most
\(\log_2(N+1)\), matching the lower bound up to a constant factor.

\paragraph{From logarithmic to infinite VC dimension.}
Take the graphs \(G_n\) on pairwise disjoint vertex sets
\(V_n\) from Appendix~\ref{app:infinite-vc-disambiguation}.
On \(X=\bigsqcup_{n\ge1}V_n\), extend each \(h\in\cH_{G_n}\) by \(\star\)
outside \(V_n\) and take the union of the resulting hypothesis classes.
Each target is supported on a single block. The first labeled example
identifies that block and suffices to predict all subsequent labels
by Lemma~\ref{lem:dimensions}. Every total disambiguation restricts on
\(V_n\) to a disambiguation of \(\cH_{G_n}\), so its VC dimension is
at least \(c\log_2 |V_n|\) for every sufficiently large \(n\), with
the same \(c>0\) for all blocks. These bounds tend to infinity.

\begin{corollary}
\label{cor:infinite-vc-disambiguation}
There exists a partial binary class of Littlestone dimension one
such that every total disambiguation has infinite VC dimension.
\end{corollary}

\paragraph{An optimal bound for arbitrary Littlestone dimension.}
To extend Theorem~\ref{thm:disambiguation} to arbitrary
Littlestone dimension \(d\), we apply our graph construction
independently in each of \(d\) blocks.
For each \(1\le d\le N\), fix a partition of \([N]\) into
\(d\) consecutive blocks \(V_1,\ldots,V_d\) with right endpoints
\(\lfloor jN/d\rfloor\) for \(j=1,\ldots,d\).
We draw \(G\sim G(N,1/2)\) only after fixing all these partitions.
Each partial hypothesis is specified by choosing, in every induced subgraph
\(G[V_j]\), a pair of separated cliques \(A_j,B_j\), either
of which may be empty. It assigns \(+1\) to the vertices of
\(\bigcup_j A_j\), \(-1\) to the vertices of \(\bigcup_j B_j\),
and is undefined elsewhere. Denote the resulting class by
\(\cH_{G,d}\), so that \(\cH_{G,1}=\cH_G\).

In Appendix~\ref{app:higher-dimension}, we prove that
\(\LD(\cH_{G,d})=d\) for every graph \(G\). Moreover, for
almost every graph \(G\) on \(N\) vertices, simultaneously
for all \(1\le d\le N\),
\[
  \min_{\cD\ \mathrm{disambiguating}\ \cH_{G,d}}\VC(\cD)
  =\Theta\!\left(d\log_2(1+N/d)\right),
\]
matching the general upper bound for partial binary classes
of Littlestone dimension \(d\) on \(N\) points.

\Needspace{0.5\textheight}
\section{Additional related work}

We have discussed most of the related work alongside our results.
Here we collect a few further connections.

\paragraph{The graph construction.}
Property~\ref{prop:uniform} counts vertices with a prescribed adjacency
pattern on a small set. Bollob\'as and Thomason~\cite{BollobasThomason1981}
estimated these counts for Paley graphs. If we color edges and nonedges
with two different colors, the same counts appear in Keevash's
typicality condition for edge-colored graphs~\cite{Keevash2019}.

\paragraph{Other constructions for disambiguation.}
Asilis et al.~\cite[Corollary~3.4]{AsilisEtAl2026} constructed a partial
class of VC dimension one with no finite-VC disambiguation. They used
a variant of Littlestone trees in which each node carries a block of
points and its children correspond to all binary labelings of the block.
Bourneuf, Kiladjian, and Thomass\'e~\cite[Corollary~4]{BKT2026} obtained
the separation at Littlestone dimension one. Their large-margin
halfspace example also illustrates why a disambiguation lower bound
alone cannot rule out private learning. At fixed margin, halfspaces
can be learned under pure differential privacy with sample complexity
independent of the ambient dimension~\cite{NUZ2020}.

\paragraph{Finite domains.}
Applying the reduction of Alon et al.~\cite{AHHM} to Pabbaraju's
graphs~\cite{Pabbaraju2026} yields a partial class of VC dimension one
on \(N\) points for which every disambiguation has size
\(N^{\Omega(\log N)}\)~\cite[p.~29]{AHMW2026}. The Sauer--Shelah--Perles
lemma then implies that every disambiguation has VC dimension
\(\Omega(\log N)\).
For almost every \(N\)-vertex graph \(G\), Theorem~\ref{thm:disambiguation}
gives the same VC lower bound for \(\cH_G\), even though its Littlestone
dimension is one and \(N+1\) predictors suffice to disambiguate it.

\paragraph{AI disclosure.}
As discussed in the introduction, we worked in close collaboration with
generative AI throughout this project. The idea of using random graphs
to give a simpler proof of the disambiguation theorem of Alon et
al.~\cite{AHHM} emerged from our initial conversations with AI. Further
discussions led us to realize that the same construction could also be
used to separate online and private learnability for partial concept
classes. We continued this collaboration as we extended the results,
simplified the proofs, and refined the exposition. The models we used
were GPT-5.6 and GPT-6.2.

\section*{Note on independent and concurrent work}
\addcontentsline{toc}{section}{Note on independent and concurrent work}
We began working on these questions nearly a year ago and obtained the
main results about four months ago. Since then, we have been simplifying
the proofs and extending the results. We had planned to spend a few more
weeks refining the exposition before posting. After learning of a preprint addressing the partial-binary and private list-learning questions
(\url{https://hexagonmath.org/2612.05143v1}), we decided to make our
independently developed results available earlier than planned. We intend
to refine the exposition in a subsequent version.

\bibliographystyle{vendor/urlbst/alphaurl}
\bibliography{ref}

\clearpage
\appendix
\section{Graph lemmas}
\label{app:construction}

We establish the basic properties of the graph class and prove the
random-graph estimate.

\subsection{One-example learning}
\label{app:dimensions}

\begin{lemma}
\label{lem:dimensions}
For every finite nonempty simple graph \(G\),
\(\VC(\cH_G)=\LD(\cH_G)=1\), and one labeled example suffices
for perfect prediction on the target's support.
\end{lemma}

\begin{proof}
On the support of a target, two distinct vertices have the same label
exactly when they are adjacent. After observing \((v,\sigma)\), predict
\(\sigma\) on \(v\) and its neighbors and \(-\sigma\) elsewhere.
In a depth-two tree, once the root label is fixed, this rule determines
the only possible label at the next vertex on any realizable path.
Thus no depth-two tree is shattered, and \(\LD(\cH_G)\le1\).
The two signs on any singleton give
\(1\le\VC(\cH_G)\le\LD(\cH_G)\).
\end{proof}

\subsection{Uniform patterns in random graphs}
\label{app:graphs}

Let \(G_N\sim G(N,1/2)\): each edge is present independently with
probability \(1/2\).

The following estimate follows from a Chernoff bound
\cite[Appendix~A.1, Corollary~A.1.14]{AlonSpencer} and a union bound.

\begin{lemma}[Uniform patterns in random graphs]
\label{lem:quantitative-patterns}
For integers \(1\le k<N\) and \(0<\nu<1\),
\[
 \Prob\bigl[G_N\text{ fails Property~\ref{prop:uniform}}
                 \text{ with parameters }(k,\nu)\bigr]
 \le 2(k+1)(2N)^k
       \exp\!\left(-\frac{\nu^2}{2^{k+2}}\,(N-k)\right).
\]
In particular, for fixed \(k\) and \(\nu\), the graph \(G_N\)
has \((k,\nu)\)-uniform patterns with probability
tending to one as \(N\to\infty\).
\end{lemma}

\begin{proof}
For a prescribed pattern on \(t\le k\) vertices, each outside
vertex independently realizes it with probability \(2^{-t}\).
Thus the count is \(\operatorname{Bin}(N-t,2^{-t})\), of mean
\((N-t)2^{-t}\ge(N-k)2^{-k}\). The Chernoff bound gives failure
probability at most \(2\exp\!\bigl(-\tfrac{\nu^2}{2^{k+2}}\,(N-k)\bigr)\).
The number of pairs consisting of a set of at most \(k\)
vertices and a pattern on it is at most
\[
 \sum_{t=0}^k\binom Nt2^t\le(k+1)(2N)^k.
\]
A union bound proves the displayed estimate. For fixed \(k,\nu\),
its exponential decay dominates the polynomial prefactor, so it
tends to zero as \(N\to\infty\).
\end{proof}

\begin{corollary}
\label{cor:half-log-patterns}
With probability \(1-o(1)\) as \(N\to\infty\), \(G_N\) has
\((k,1/(50k))\)-uniform patterns simultaneously for all integers
\(1\le k\le \tfrac12\log_2 N\).
\end{corollary}

\begin{proof}
Take \(K=\lfloor\tfrac12\log_2 N\rfloor\). It suffices to check this
largest \(K\), since uniform patterns at \(K\) cover all smaller sets
and \(1/(50K)\le 1/(50k)\) for \(k\le K\).
Apply Lemma~\ref{lem:quantitative-patterns} with
\(\nu=1/(50K)\). Since \(2^K\le\sqrt N\) and \(K=O(\log N)\),
the failure probability is at most
\[
 \exp\!\left(O((\log N)^2)
       -\Omega\!\left(\frac{\sqrt N}{(\log N)^2}\right)\right)=o(1).
\]
\end{proof}

\section{One countable class for both separations}
\label{app:disambiguation-results}
\label{app:infinite-vc-disambiguation}

Theorem~\ref{thm:privacy-partial} and
Corollary~\ref{cor:infinite-vc-disambiguation} can use the same
graphs. Indeed, almost every \(N\)-vertex graph \(G\) has both the
uniform patterns of Corollary~\ref{cor:half-log-patterns} and the
disambiguation lower bound of Theorem~\ref{thm:disambiguation}.

For each \(n\ge1\), take such a graph \(G_n\) on a fresh vertex set
\(V_n\) large enough that \(512n\le\tfrac12\log_2 |V_n|\).
The first property lets us run the
experiment of Section~\ref{sec:random-target-experiment} at sample
size \(n\). The second forces every disambiguation of \(\cH_{G_n}\)
to have VC dimension at least \(c\log_2 |V_n|\) for an absolute \(c>0\).

Extend each \(h\in\cH_{G_n}\) by \(\star\) outside \(V_n\) and let
\(\cH\) be the union of the resulting classes. The arguments in
Sections~\ref{sec:binary-privacy-bound} and~\ref{sec:finite-vc-disambiguation}
now apply to this one countable class. It contains both singleton
targets at every vertex and has \(\VC(\cH)=\LD(\cH)=1\).

This is the smallest possible Littlestone dimension in
Theorem~\ref{thm:privacy-partial}. At dimension zero, no point admits
both signs, so a single total predictor extends every concept.
Returning it without reading the sample is private and gives zero error.

\section{Private learning on finite domains at Littlestone dimension one}
\label{app:quantitative-privacy}
\label{app:privacy-proof}

One labeled example suffices for perfect prediction on the support of
any target in \(\cH_G\) (Lemma~\ref{lem:dimensions}). How many examples
do we need if we also require privacy? For almost every \(N\)-vertex
graph, the answer is \(\Theta(\log N)\) at the accuracy and confidence
used in the proof of Theorem~\ref{thm:privacy-partial}, with
\(\epsilon=1\) and negligible privacy slack. This is the largest
possible order for a partial binary class of Littlestone dimension
one on \(N\) points.

We first fix the privacy slack \(\delta\). Privately selecting a
predictor from a small disambiguation costs \(O(\log N)\) examples.
Running a nonprivate learner on a random subsample costs
\(O(1/\delta)\). Corollary~\ref{cor:privacy-slack-tradeoff} shows
that the smaller of these bounds is tight for almost every graph.

\begin{proposition}
\label{prop:ld-one-private-upper}
Fix \(\alpha,\beta\in(0,1)\) and \(\epsilon>0\).
Every partial binary class \(\cH\) of Littlestone dimension at most one on
\(N\ge1\) points admits, for each \(0\le\delta\le1\), an
\((\epsilon,\delta)\)-private, \((\alpha,\beta)\)-accurate learner using
\[
 O_{\alpha,\beta,\epsilon}\!\left(\min\{\log(N+1),1/\delta\}\right)
\]
examples, with \(1/0=+\infty\) in the pure-private case.
\end{proposition}

\begin{proof}
The mistake-bound construction of Alon et al.~\cite[Section~2.4.3
and Theorem~47]{AHHM} gives a total disambiguation \(\cD\) of \(\cH\) of size at most
\(\sum_{j=0}^{\LD(\cH)}\binom Nj\le N+1\).
Every distribution realizable by \(\cH\) is also realizable by
\(\cD\), so the finite-class private learner of Kasiviswanathan
et al.~\cite[Theorem~3.4 and the following remark]{KLNRS2011}
gives a pure \(\epsilon\)-private learner using
\(O_{\alpha,\beta,\epsilon}(\log(N+1))\) examples.

Now suppose \(\delta>0\). Since \(\VC(\cH)\le1\),
\cite[Theorem~34]{AHHM} gives an \((\alpha,\beta)\)-accurate
nonprivate learner using \(t=O_{\alpha,\beta}(1)\) examples.
Run it on a uniformly chosen subset of \(t\) input positions.
The selected observations are still i.i.d., so accuracy is preserved.
On neighboring datasets, couple the selected positions and the
learner's coins. The outputs can differ only when the changed
position is selected, with probability \(t/n\). Taking
\(n\ge t/\delta\) gives \((0,\delta)\)-privacy. Both learners satisfy
\((\epsilon,\delta)\)-privacy, so we may use whichever needs fewer examples.
\end{proof}

\Needspace{10\baselineskip}
\begin{corollary}[Optimal sample complexity for almost all graphs]
\label{cor:privacy-slack-tradeoff}
For almost every graph \(G\) on \(N\) vertices, the minimum number of
examples needed by a \((1,\delta)\)-private, \((1/1000,1/1000)\)-accurate
learner for \(\cH_G\) is
\begin{equation}
 \Theta\!\left(\min\left\{\log N,\frac1\delta\right\}\right)
 \label{eq:privacy-slack-tradeoff}
\end{equation}
uniformly for all \(0\le\delta\le1/4\), with \(1/0=+\infty\).
For any fixed negligible slack \(\delta(n)\), the least sample
threshold \(m\) for which a learner can meet both guarantees at
every \(n\ge m\) is \(\Theta(\log N)\).
\end{corollary}

\begin{proof}
Put \(n_0=\lfloor(\log_2 N)/1024\rfloor\).
Since \(512n_0\le\lfloor(\log_2 N)/2\rfloor\),
Corollary~\ref{cor:half-log-patterns} gives the
\hyperref[sec:random-target-experiment]{sampling assumptions} for every
\(1\le n\le n_0\) on almost every \(N\)-vertex graph. Fix such a graph.
Corollary~\ref{cor:finite-privacy} excludes every sample size
\(n\le n_0\) with \(n\delta\le1/4\). Thus any learner with the stated
guarantees needs
\[
 n>\min\left\{n_0,\frac1{4\delta}\right\}
\]
examples. Since \(n_0=\Theta(\log N)\), this gives the lower bound.

Proposition~\ref{prop:ld-one-private-upper} gives the matching upper
bound since \(\LD(\cH_G)=1\) by Lemma~\ref{lem:dimensions}.

For negligible \(\delta(n)\), we have \(n_0\delta(n_0)\le1/4\) for
large \(N\). The lower bound above thus rules out \(n=n_0\), so
\(m>n_0\). The pure-private learner in
Proposition~\ref{prop:ld-one-private-upper} achieves the matching
\(O(\log N)\) threshold.
\end{proof}

\Needspace{12\baselineskip}
\section{Multiclass proofs}
\label{app:multiclass}

We prove the first assertion of Theorem~\ref{thm:multiclass-privacy},
verify that the example in the second assertion has Littlestone
dimension two, and give sample bounds for its finite versions.
The proofs in Appendices~\ref{app:multiclass-ld-one}
and~\ref{app:multiclass-private-upper} use the same private voting
rule. In the first, a mistake by a fixed predictor identifies the
target. In the second, a tag does.

\subsection{Private learning at Littlestone dimension one}
\label{app:multiclass-ld-one}

\begin{proof}[Proof of the first assertion of Theorem~\ref{thm:multiclass-privacy}]
Let \(\mathcal C\) be a nonempty total class with \(\LD(\mathcal C)\le1\).
At each \(x\), at most one label is shared by two distinct hypotheses.
Otherwise we could query \(x\) and, on each branch, a point where
the two hypotheses disagree, shattering a tree of depth two.
Fix a default predictor \(b\) before sampling. At each \(x\), it
predicts the shared label if one exists and any label otherwise.

Thus every mistake of \(b\) on a realizable example identifies the
target. Each example \((x,y)\) with \(y\ne b(x)\) casts one vote for
the unique \(h\in\mathcal C\) with \(h(x)=y\), if one exists.
All other examples abstain.

\emph{A private voting rule.}
We use a variant of Vadhan's stability-based mode
estimator~\cite[Proposition~7.3.4]{Vadhan2017} that tests the winner's
lead directly.
If there are no votes or a tie for first place, release nothing.
Otherwise let \(m\) be the winner's lead over the runner-up,
counting the runner-up's votes as zero if all votes agree.
For \(0<\epsilon\le1\) and \(0<\delta\le1/2\), release the winner if
\[
  m+Z>\tau,\qquad Z\sim\operatorname{Lap}(2/\epsilon),\qquad
  \tau=2+\frac{2}{\epsilon}\log\frac1\delta.
\]
If the test fails, release nothing. The learner outputs the released
hypothesis, defaulting to \(b\).

Replacing one example changes any pairwise vote margin by at most
two. If neighboring samples have the same unique leader, \(m\)
therefore changes by at most two and the Laplace mechanism gives
\(\epsilon\)-privacy. Otherwise any lead is
at most two, so each sample has release probability at most
\(\Prob[Z>\tau-2]=\delta/2\). Hence the probabilities of any output
event differ by at most \(\delta/2\) in this case. This proves
\((\epsilon,\delta)\)-privacy on all samples.

\emph{Accuracy.}
For any distribution \(P\) realized by \(h^\star\), all votes go
to \(h^\star\).
If \(\operatorname{err}_P(b)\le\alpha\), either output is accurate.
Otherwise each example votes for \(h^\star\) with probability above
\(\alpha\). For
\[
  n\ge\frac{8}{\alpha\epsilon}\log\frac{4}{\beta\delta},
\]
a Chernoff bound gives at least
\(n\alpha/2\ge\tau+(2/\epsilon)\log(1/\beta)\) votes except with
probability at most \(\beta/2\). The Laplace lower tail contributes
at most another \(\beta/2\), so the test releases \(h^\star\) with
probability at least \(1-\beta\).

Taking \(\epsilon=1\) and \(\delta(n)=e^{-\sqrt n}\) makes the
right-hand side \(O_{\alpha,\beta}(\sqrt n)\), so the bound holds
for all sufficiently large \(n\).
\end{proof}

Totality matters here. Two partial hypotheses can differ only in
where they are defined, leaving no point at which both give
different labels.

\Needspace{13\baselineskip}
\subsection{Littlestone dimension of the free disambiguation}
\label{app:multiclass-lifting-dimension}

Let \(\cH\) be a graph class on at least two vertices or the countable
disjoint union in Appendix~\ref{app:infinite-vc-disambiguation}.
In either case \(\LD(\cH)=1\), so Lemma~\ref{lem:multiclass-lifting-dimension}
gives \(\LD(\widetilde{\cH})\le2\). To see that equality holds, choose distinct vertices \(x,z\),
both in one block in the case of the disjoint union. For each sign
\(\sigma\), start with the singleton target labeling \(x\) by \(\sigma\).
A second target extends it to \(\{x,z\}\) by labeling \(z\) with
\(\sigma\) if \(x,z\) are adjacent and \(-\sigma\) otherwise.
The two lifted predictors agree at \(x\). At \(z\), the singleton
predicts its tag and the extension predicts a binary label. Thus
either sign at the root \(x\) allows a second split at \(z\), so the
lifted class shatters a tree of depth two.

\subsection{Sample bounds for the finite multiclass lifting}
\label{app:multiclass-private-upper}

How much does adding tags change the sample complexity?
The reduction in Section~\ref{sec:multiclass-privacy} transfers both
lower bounds of Corollary~\ref{cor:privacy-slack-tradeoff} from
\(\cH_G\) to \(\widetilde{\cH}_G\). For almost every \(N\)-vertex
graph, the optimal sample threshold remains \(\Theta(\log N)\) at
\(\alpha=\beta=1/1000\), \(\epsilon=1\), and \(\delta(n)=e^{-\sqrt n}\).
The matching upper bound follows from
Proposition~\ref{prop:tagged-private-upper} below since
\(\log(1/\delta(n))=o(n)\).

The key observation is that every tagged example identifies the target.
If tags are frequent, we can release the target privately. If they
are rare, we can afford to err on all of them.

\begin{proposition}
\label{prop:tagged-private-upper}
Let \(\cH\) be a partial binary class of Littlestone dimension at most
one on \(N\ge1\) points. Its free disambiguation \(\widetilde{\cH}\)
admits an \((\epsilon,\delta)\)-private, \((\alpha,\beta)\)-accurate
learner whenever
\[
 n\ge \frac{C}{\alpha\epsilon}\log\frac{N+1}{\beta\delta},
\]
where \(C\) is universal, \(0<\alpha,\beta<1\), \(0<\epsilon\le1\),
and \(0<\delta\le1/2\).
\end{proposition}

\begin{proof}
We construct a private learner \(\widetilde F\) for \(\widetilde{\cH}\)
using the pure \(\epsilon\)-private binary learner \(F\) from the proof
of Proposition~\ref{prop:ld-one-private-upper}. The idea is to split
the sample at its midpoint. We use one half to try to identify the
target privately and the other to learn a binary predictor in case
the vote releases no tag. Running both procedures lets \(\widetilde F\)
handle either case without knowing how frequent tags are.

On the first half, \(\widetilde F\) applies the
\((\epsilon,\delta)\)-private voting rule of
Appendix~\ref{app:multiclass-ld-one}. Each tagged example votes for
its tag and binary examples abstain.

On the second half, \(F\) uses the exponential mechanism to select
a predictor \(g\) from the binary disambiguation \(\cD\) of \(\cH\)
of size at most \(N+1\). It counts only mistakes on examples with
binary labels. Tagged examples contribute zero loss to every candidate.

If the vote releases a tag \(u_h\), then \(\widetilde F\) returns
\(\widetilde h\). Otherwise it returns \(g\).

\emph{Privacy.}
Replacing one example changes each candidate's mistake count by at
most one, even if a tag is replaced by a binary label. Thus the
exponential mechanism is \(\epsilon\)-private. The two procedures
use disjoint halves and independent randomness, so their joint output
is \((\epsilon,\delta)\)-private even on unrealizable samples.
The final choice is postprocessing.

\emph{Accuracy.}
Fix a distribution \(P\) realized by \(\widetilde h\), and let \(q\)
be the probability of a tag. Every observed tag is \(u_h\), so whenever
the vote releases a tag, \(\widetilde F\) returns the target itself.
If \(q>\alpha/2\), the argument of Appendix~\ref{app:multiclass-ld-one}
with accuracy parameter \(\alpha/2\) shows that this happens with
probability at least \(1-\beta\).

If \(q\le\alpha/2\), it suffices to bound the error of \(g\).
Some member of \(\cD\) extends \(h\) and hence has zero loss on
all binary examples from \(P\). The realizable finite-class guarantee
for the exponential mechanism~\cite[Theorem~3.4 and the following
remark]{KLNRS2011} therefore gives, with probability at least \(1-\beta\),
\[
  \operatorname{err}_P(g)
  =q+\Prob_{(x,y)\sim P}[y\in\{-1,+1\},\,g(x)\ne y]
  \le q+\alpha/2\le\alpha.
\]

The vote needs \(O((\alpha\epsilon)^{-1}\log(1/(\beta\delta)))\)
examples and \(F\) needs
\(O((\alpha\epsilon)^{-1}\log((N+1)/\beta))\).
For a sufficiently large universal \(C\), the stated bound on \(n\)
therefore suffices for both halves.
\end{proof}

\Needspace{12\baselineskip}
\section{Optimal disambiguation bounds at every Littlestone dimension}
\label{app:higher-dimension}

Theorem~\ref{thm:disambiguation} gives a tight logarithmic bound at
Littlestone dimension one. We show that the same construction on
\(d\) blocks attains the optimal bound \(\Theta(d\log_2(1+N/d))\).
With high probability, a single random graph on \(N\) vertices
gives this bound simultaneously for all \(1\le d\le N\).

\paragraph{The class.}
For each \(1\le d\le N\), partition \([N]\) into \(d\) consecutive
blocks \(V_1,\ldots,V_d\) with right endpoints \(\lfloor jN/d\rfloor\).
Given a graph \(G\) on \([N]\), choose two separated cliques in each
block, one positive and one negative, leaving all other vertices
undefined. Either clique may be empty. Formally, let
\[
  \cH_{G,d}
    =\bigl\{h:[N]\to\{-1,+1,\star\}\mid
      h|_{V_j}\in\cH_{G[V_j]}\text{ for every }j\bigr\}.
\]
Edges between blocks play no role, so every combination of partial
hypotheses on the individual blocks defines a member of \(\cH_{G,d}\).
For \(d=1\), we recover \(\cH_{G,1}=\cH_G\).

For every \(G\), running the learner of Lemma~\ref{lem:dimensions}
separately in each block gives at most one mistake per block.
Conversely, choosing one vertex from each block gives a set of
\(d\) vertices that can be labeled arbitrarily. Hence
\(\VC(\cH_{G,d})=\LD(\cH_{G,d})=d\).

\begin{theorem}
\label{thm:higher-dimensional-disambiguation}
With probability \(1-o(1)\) over \(G\sim G(N,1/2)\) as \(N\to\infty\),
simultaneously for all \(1\le d\le N\),
\[
  \min_{\cD\ \mathrm{disambiguating}\ \cH_{G,d}}\VC(\cD)
  =\Theta\!\left(d\log_2(1+N/d)\right).
\]
The constants are absolute.
\end{theorem}

\paragraph{The general upper bound.}
We first recall why this is the largest possible order for any
partial binary class of Littlestone dimension \(d\) on \(N\) points.

\begin{proposition}[{\cite[Section~2.4.3 and Theorem~47]{AHHM}}]
\label{prop:disambiguation-mistake-count}
Every partial binary class \(\cH\) on \(N\) points with \(\LD(\cH)=d\)
admits a total disambiguation of size at most
\(\sum_{i=0}^d\binom Ni\). For \(1\le d\le N\), its VC dimension
is at most \(\log_2\sum_{i=0}^d\binom Ni\le d\log_2(eN/d)\).
\end{proposition}

\begin{proof}
Fix an order of the points and a deterministic online learner with
mistake bound \(d\). To extend \(h\in\cH\), visit each point in order
and record the learner's prediction. Whenever \(h\) is defined and
the prediction is wrong, correct the recorded label and feed the
labeled point to the learner. Leave the learner's history unchanged
at all other points.

The recorded labels extend \(h\). The learner sees only a realizable
sequence on which it errs at every step, so we make at most \(d\)
corrections. Their positions determine the entire extension. To
reconstruct it, replay the learner, flipping its prediction and
updating its history exactly at those positions. Counting the
possible sets of correction positions gives the size bound.
\end{proof}

\paragraph{From one clique to a union of cliques.}
The key step in the proof of Theorem~\ref{thm:disambiguation} was
to find a single \(2r\)-clique on which the disambiguation \(\cD\)
realizes \(2^{\Omega(r)}\) distinct labelings. To gain a factor of
\(d\) when the blocks are large, we will choose one \(2r\)-clique
in each of \(b\ge d/2\) blocks so that \(\cD\) realizes
\(2^{\Omega(br)}\) distinct labelings on their union.

We cannot simply multiply the numbers of labelings on the
individual cliques, since labelings realized separately by
\(\cD\) need not be realized together by a single predictor.
We circumvent this difficulty by constructing a bipartite graph
whose vertices are unions of cliques, one from each of the
\(b\) blocks. In the following lemma, we apply the orientation
argument of Section~\ref{sec:finite-vc-disambiguation} to this
graph, obtaining a lower bound on the number of distinct
labelings of the entire union in a single counting argument.

\begin{lemma}[Labelings on a union of cliques]
\label{lem:disambiguation-union-cliques}
Suppose that \(b\ge 1\) of the blocks each contain an induced subgraph
with \((3r,1/(150r))\)-uniform patterns for some integer \(r\ge 1\).
For every total disambiguation \(\cD\) of \(\cH_{G,d}\), we can choose
one \(2r\)-clique in each of these blocks so that \(\cD\) realizes
at least \(2^{br/2-b-1}\) distinct labelings on their union.
\end{lemma}

\begin{proof}
We construct a bipartite graph on unions of cliques. Index the
chosen subgraphs by \(1,\ldots,b\). On each side place a copy of
every set \(Q=Q_1\cup\cdots\cup Q_b\), where \(Q_j\) is a \(2r\)-clique
in the \(j\)-th subgraph. Join \(Q\) on the left to \(R\) on the right
if, in every block \(j\), we have \(|Q_j\cap R_j|=r\) and the cliques
\(Q_j\setminus R_j\) and \(R_j\setminus Q_j\) are separated.
Uniform patterns guarantee such a pair in every chosen subgraph.

Each edge \(e=(Q,R)\) thus defines a member of \(\cH_{G,d}\),
positive on \(Q\setminus R\), negative on \(R\setminus Q\), and
undefined elsewhere. Fix one extension \(g_e\in\cD\) for each edge.

\paragraph{Orienting the edges.}
As in Section~\ref{sec:finite-vc-disambiguation}, the negative
vertices of \(Q\) and the positive vertices of \(R\) partition
the intersection,
\[
  Q\cap R
  =\{x\in Q:g_e(x)=-1\}\mathbin{\dot\cup}
   \{x\in R:g_e(x)=+1\},
  \qquad |Q\cap R|=br.
\]
Direct \(e\) toward \(Q\) if at least \(br/2\) vertices of the
intersection are negative, and toward \(R\) otherwise.

\paragraph{From a labeling to possible neighbors.}
Fix a left endpoint \(Q\) and a labeling \(f\) induced on it by
an incoming edge. Write \(T_j=\{x\in Q_j:f(x)=-1\}\) and
\(t_j=|T_j|\). Every incoming edge \((Q,R)\) inducing \(f\) satisfies
\[
  T_j\subseteq Q_j\cap R_j\quad\text{for every }j,
  \qquad \sum_{j=1}^b t_j\ge br/2.
\]
The orientation controls only the sum. For instance, with two
blocks we may have \(t_1=r\) and \(t_2=0\). We therefore keep the
bound \(2^{-t_j}\) from \eqref{eq:halves-containing-trace} for the
fraction of halves of \(Q_j\) containing \(T_j\). By
\eqref{eq:intersection-multiplicities}, the fraction of neighbors
\(R_j\) of \(Q_j\) containing \(T_j\) is at most
\[
  2\,\frac{\binom{2r-t_j}{r-t_j}}{\binom{2r}{r}}
  \le 2\cdot 2^{-t_j}.
\]

Every choice of one neighbor \(R_j\) per block gives exactly one
neighbor \(R\) of \(Q\). For fixed \(f\), the conditions
\(T_j\subseteq R_j\) restrict these choices separately, even though
\(g_e\) may depend on all the blocks. Hence the fraction of all
incident edges that point toward \(Q\) and induce \(f\) is at most
\[
  \prod_{j=1}^b \bigl(2\cdot 2^{-t_j}\bigr)
  =2^{b-\sum_j t_j}\le 2^{b-br/2}.
\]
At a right endpoint the same argument uses the positive vertices.

\paragraph{Finding a union with many labelings.}
Each edge points toward one of its two endpoints, so some endpoint
\(Q\) of positive degree receives at least half of its incident edges.
Grouping these edges by their restrictions \(g_e|_Q\) gives
\[
  \frac12\le\frac{\deg^-(Q)}{\deg(Q)}
  \le \bigl|\{g|_Q:g\in\cD\}\bigr|\cdot 2^{b-br/2}.
\]
Hence \(\cD\) realizes at least \(2^{br/2-b-1}\) distinct labelings
on \(Q\).
\end{proof}

\begin{proof}[Proof of Theorem~\ref{thm:higher-dimensional-disambiguation}]
The upper bound follows from
Proposition~\ref{prop:disambiguation-mistake-count}.
For the lower bound, fix \(1\le d\le N\) and a total
disambiguation \(\cD\) of \(\cH_{G,d}\).
Each block has size either \(m=\lfloor N/d\rfloor\) or \(m+1\).
For convenience, we consider only the first \(m\) vertices
of each block.

\paragraph{How many blocks do we need?}
Assume first that \(m\ge m_0\) for a sufficiently large absolute
constant \(m_0\). As in the proof of Theorem~\ref{thm:disambiguation}, set
\[
  r=\lfloor(\log_2 m)/6\rfloor
  \qquad\text{and}\qquad
  \nu=\frac{1}{150r}.
\]
Call a block good if the graph on its first \(m\) vertices has
\((3r,\nu)\)-uniform patterns. If \(b\ge 1\) blocks are good,
Lemma~\ref{lem:disambiguation-union-cliques} gives a
union of \(b\) cliques on which \(\cD\) realizes at least
\[
  2^{br/2-b-1}\ge 2^{br/4}
\]
distinct labelings, where the inequality holds for \(r\ge 8\).
Since this union has only \(2br\) vertices, the
Sauer--Shelah--Perles lemma gives, exactly as in
Section~\ref{sec:finite-vc-disambiguation},
\[
  \VC(\cD)=\Omega(br)
          =\Omega\!\left(b\log_2(1+N/d)\right).
\]

Thus it suffices that at least half the blocks are good.

\paragraph{Enough good blocks for all \(d\).}
For fixed \(d\), the graphs on the first \(m\) vertices of each block
are independent copies of \(G(m,1/2)\). Since \(3r\le\tfrac12\log_2 m\),
the estimate in the proof of Corollary~\ref{cor:half-log-patterns}
shows that the probability of a bad block decays faster than any
inverse polynomial in \(m\). Choose \(m_0\) large enough that this
probability is at most \(1/(4m^4)\) and \(r\ge 8\) whenever \(m\ge m_0\).

If fewer than half the blocks are good, at least \(d/2\) are bad.
By independence and a union bound over at most \(2^d\) choices of
these blocks,
\[
  \Prob[\text{fewer than half the blocks are good}]
  \le 2^d\left(\frac{1}{4m^4}\right)^{d/2}
  = m^{-2d}\le \frac{4}{N^2}.
\]
Indeed, \(m^{d-1}\ge 2^{d-1}\ge d\), so \(m^d\ge md>N/2\).
A union bound over all \(d\) with \(m\ge m_0\) now gives a failure
probability of at most \(4/N\).

Finally, when \(m<m_0\), the desired lower bound is simply
\(\Omega(d)\), since \(N/d<m_0\). It holds for every graph
\(G\), as \(\cH_{G,d}\) already shatters a set of \(d\)
vertices and every disambiguation preserves these labelings.
\end{proof}

\paragraph{Comparison with prior work.}
Cheung et al.~\cite[Theorem~12, ICALP version]{CHHH2023} constructed
a class of Littlestone dimension between \(d\) and \(d+1\) for which
the disambiguation produced by the Standard Optimal Algorithm has
VC dimension \(\Omega(d\log_2(N/d))\).
Theorem~\ref{thm:higher-dimensional-disambiguation} gives a class
of Littlestone dimension exactly \(d\) for which the optimal lower
bound \(\Omega(d\log_2(1+N/d))\) holds for \emph{every} total
disambiguation.

\end{document}